\documentclass[twoside]{article}
\usepackage{amssymb}
\usepackage[preprint]{aistats2027}
\usepackage[round]{natbib}

\usepackage[letterpaper,left=0.9in,right=0.9in,top=1.0in,bottom=1.0in]{geometry}
\usepackage{times}
\usepackage[T1]{fontenc}
\usepackage[utf8]{inputenc}
\usepackage{amsmath,amssymb,amsthm}
\usepackage{listings}
\usepackage{graphicx}
\usepackage{booktabs}
\usepackage{siunitx}
\usepackage{colortbl}
\usepackage{xcolor}
\usepackage{caption}
\usepackage{mdframed}
\usepackage{microtype}
\usepackage{url}
\usepackage[round]{natbib}
\usepackage{tikz}
\usepackage{pgfplots}
\pgfplotsset{compat=1.17}
\usetikzlibrary{positioning,arrows.meta,fit,backgrounds,calc}
\usepgfplotslibrary{groupplots}

\definecolor{okblue}{RGB}{0,114,178}
\definecolor{okorange}{RGB}{230,159,0}
\definecolor{okgreen}{RGB}{0,158,115}
\definecolor{okgrey}{RGB}{120,120,120}
\definecolor{okvermillion}{RGB}{213,94,0}
\definecolor{okpurple}{RGB}{204,121,167}
\definecolor{oksky}{RGB}{86,180,233}
\pgfplotsset{
  paperaxis/.style={
    axis lines=left,
    axis line style={okgrey!70, line width=0.5pt, -},
    tick style={okgrey!70, line width=0.5pt},
    tick align=outside,
    tick label style={font=\scriptsize},
    label style={font=\scriptsize},
    legend style={font=\scriptsize, draw=none, fill=none},
    ymajorgrids, grid style={okgrey!18, line width=0.4pt},
    clip mode=individual,
    every axis plot/.append style={line width=1.0pt},
  },
  paperwide/.style={paperaxis, width=0.99\columnwidth, height=3.7cm},
}
\usepackage[colorlinks=true,linkcolor=black,citecolor=black,urlcolor=blue]{hyperref}

\newtheorem{theorem}{Theorem}
\newtheorem{proposition}[theorem]{Proposition}
\newtheorem{corollary}[theorem]{Corollary}
\newtheorem{lemma}[theorem]{Lemma}
\theoremstyle{definition}
\newtheorem{assumption}{Assumption}

\definecolor{oursrow}{RGB}{232,242,248}

\begin{document}

%

%

\twocolumn[

\aistatstitle{Best-of-$N$ Selection with Discrete Judges:\\Exact Analysis and Rubric Design}


\aistatsauthor{
    Samir Abdaljalil \quad Erchin Serpedin \And Hasan Kurban
}

\aistatsaddress{
    Texas A\&M University \And Hamad Bin Khalifa University
}
]

\begin{abstract}
Test-time selection generates multiple candidates and uses a judge to choose the highest-scoring response. Existing analyses largely assume continuous scores, although deployed judges often produce discrete ratings that create ties and limit selection. We derive an exact expression for expected selection quality under discrete scoring and show that performance approaches a ceiling determined by the quality of top-scoring candidates, with convergence controlled by top-score frequency. The candidate pool required to approach this ceiling scales approximately with the inverse top-score frequency, and additional rubric levels matter primarily when the highest score is difficult to reach.
These results make rubric design part of the test-time scaling problem. In controlled experiments, adjusting the top-score threshold improves selected quality by $0.93$ standard deviations without additional judge calls. Experiments with real LLM judges further show that rubric strictness changes how selection scales with candidate pool size and that pooled top-score frequencies can obscure prompt-level variation. Together, these findings identify top-score selectivity relative to candidate pool size as a practical diagnostic for rubric design and test-time budget allocation. Code repository to reproduce the experiments is available: 
\url{https://github.com/sabdaljalil2000/best-of-n-judges}.
\end{abstract}

\section{Introduction}\label{sec:introduction}

Selecting the highest-scoring response from a set of candidates has become a common strategy for improving language model performance at test time, including best-of-$N$ and judge-based decoding \citep{snell2024scaling,wu2025mbr}. Most existing analyses study this setting under continuous reward signals \citep{halder2026demystifying,huang2025bon,sriraman2026revisiting}. In practice, however, many judges return only a small number of discrete ratings or binary outcomes. These scores create ties, particularly among highly rated candidates \citep{landesberg2026bon}, and can therefore limit the benefit of drawing additional samples. Rating-token probabilities can sometimes recover a finer-grained signal \citep{liu2023geval}, but they are unavailable for many APIs, verifiers, and human evaluations. This raises a basic design question that is largely absent from continuous-score analyses: how should the scoring rubric itself be chosen when candidate pool size, score granularity, and repeated judgments all compete for the same test-time budget?

\begin{figure}[t]
\centering
\begin{tikzpicture}
\begin{axis}[
  paperaxis, width=0.99\columnwidth, height=4.5cm,
  xlabel={top threshold $t_{K-1}$ (sd of the population score)},
  ylabel={$\mathbb{E}[Q_{\hat\imath}]$ (sd)},
  xmin=-0.2, xmax=8.9, ymin=-0.06, ymax=1.98,
  xtick={0,2,4,6}, ytick={0,0.5,1,1.5},
]
\addplot[draw=none, fill=okgrey!12, forget plot]
  coordinates {(4.1,-0.06)(8.9,-0.06)(8.9,1.98)(4.1,1.98)} \closedcycle;
\addplot[okvermillion] coordinates
  {(0.00,0.468)(1.00,0.679)(2.00,0.916)(3.00,1.172)(3.50,1.304)(4.00,1.437)(4.50,1.551)(5.00,1.617)(5.50,1.641)(6.00,1.646)(6.50,1.647)(7.00,1.646)(7.50,1.645)};
\addplot[okblue] coordinates
  {(0.00,0.468)(1.00,0.679)(2.00,0.916)(3.00,1.172)(3.50,1.304)(4.00,1.434)(4.50,1.512)(5.00,1.478)(5.50,1.383)(6.00,1.323)(6.50,1.326)(7.00,1.374)(7.50,1.440)};
\addplot[okgrey!75] coordinates
  {(0.00,0.468)(1.00,0.679)(2.00,0.916)(3.00,1.172)(3.50,1.304)(4.00,1.427)(4.50,1.430)(5.00,1.164)(5.50,0.742)(6.00,0.387)(6.50,0.175)(7.00,0.071)(7.50,0.027)};
\addplot[only marks, mark=*, mark size=1.9, okblue, forget plot] coordinates {(1.20,0.725)};
\addplot[only marks, mark=*, mark size=1.9, okvermillion, forget plot] coordinates {(6.25,1.647)};
\draw[<->, okgrey!85, line width=0.6pt] (axis cs:8.15,0.725) -- (axis cs:8.15,1.647);
\node[font=\scriptsize, okgrey!95, anchor=east] at (axis cs:8.10,1.19) {+$0.93$ SD};
\addplot[okgrey!55, dotted, line width=0.6pt, forget plot]
  coordinates {(1.20,0.725)(8.15,0.725)};
\addplot[okgrey!55, dotted, line width=0.6pt, forget plot]
  coordinates {(6.25,1.647)(8.15,1.647)};
\node[font=\scriptsize, okblue, anchor=north west] at (axis cs:1.32,0.68) {typical rubric};
\node[font=\scriptsize, okvermillion, anchor=south east] at (axis cs:7.45,1.74) {$K{=}20$};
\node[font=\scriptsize, okblue,       anchor=north]      at (axis cs:6.05,1.21) {$K{=}5$};
\node[font=\scriptsize, okgrey!85,    anchor=south west] at (axis cs:6.55,0.30) {$K{=}2$};
\node[font=\scriptsize\itshape, okgrey!95, anchor=north west]
  at (axis cs:4.28,1.96) {$Nq\lesssim1$};
\draw[okgrey!60, line width=0.5pt, dashed] (axis cs:4.1,-0.06) -- (axis cs:4.1,1.90);
\end{axis}
\end{tikzpicture}
\caption{\textbf{The design variable is the bar, not the scale.} Expected quality
of the selected candidate against the position of the judge's top threshold, at a
fixed pool of $N=256$ and one call per candidate. Left of the shaded region all
three grids give \emph{identical} values: fifteen extra levels are worth nothing
while the top level is being reached. Right of it they separate, and a two-level
judge whose single bar nobody clears collapses to near-random selection while a
twenty-level grid holds its value on the levels below. A typical five-level
rubric sits at the filled blue point and scores $0.72$; the same judge, the same
number of calls, and a better-placed bar scores $1.65$, a gain of $0.93$ standard deviations. }
\label{fig:teaser}
\end{figure}
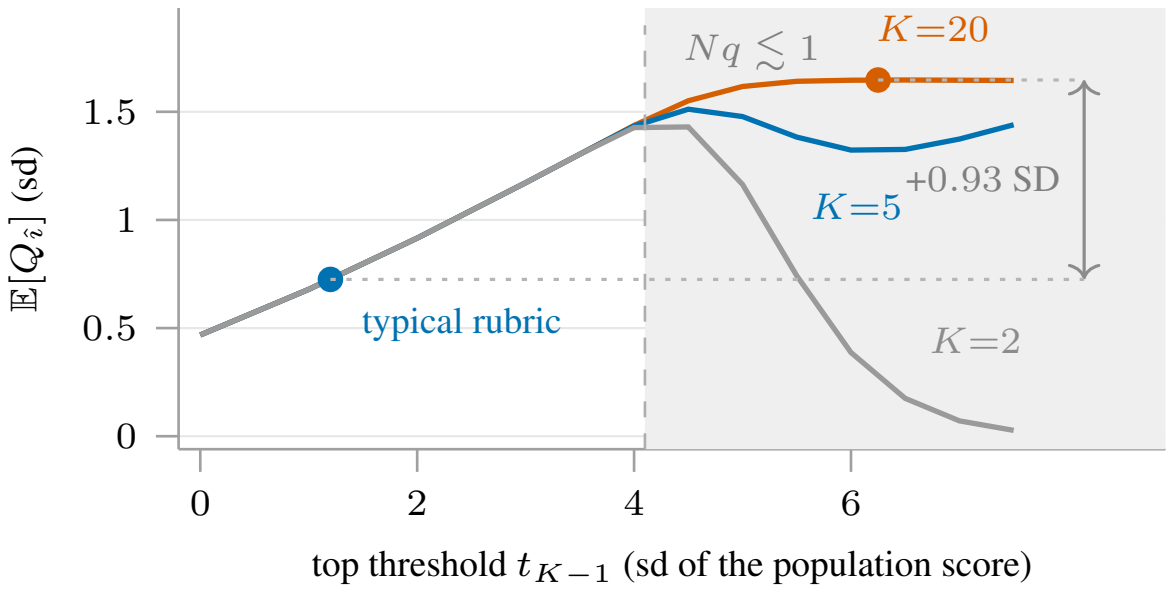

The key difference is that a discrete judge eventually loses the ability to distinguish among the best candidates. We show that expected selected quality can be written exactly in terms of the judge's score distribution and the quality associated with each score level. As the candidate pool grows, selection approaches the conditional quality of candidates receiving the highest score, while the frequency of that score determines how quickly saturation occurs. For small top-score probability $q$, the number of candidates required to approach this ceiling grows on the order of $1/q$, up to a logarithmic factor. The same structure explains when additional rubric levels are useful: once the highest score is reached frequently, intermediate levels rarely affect the selected candidate; when it is difficult to reach, those levels preserve distinctions that would otherwise be lost. Figure~\ref{fig:teaser} illustrates this trade-off: changing the placement of the highest-score threshold can matter more than adding further score levels. The quantity $Nq$ therefore provides a simple diagnostic for the interaction between rubric selectivity and candidate pool size. The analysis also characterizes the information limit of score-only selection and the trade-off between increasing the top-score threshold and repeating judgments under a fixed evaluation budget.

These predictions are examined through controlled simulations and experiments with real LLM judges. In the reference configuration, changing only the top-score threshold improves selected quality by $0.93$ standard deviations without increasing the number of judge calls. A controlled strictness intervention with an LLM judge changes the top-score frequency from $0.768$ under lenient scoring to $0.111$ under strict scoring and substantially alters how selection quality scales with candidate pool size. Prompt-level analysis further shows that pooled selectivity can conceal substantial heterogeneity across prompts. Additional experiments examine the relationship between rubric granularity, inter-judge agreement, and label-free calibration. Taken together, these results show that rubric design is part of the test-time scaling problem itself: the value of drawing more candidates depends on how the judge distributes its highest scores.

\section{Related work}\label{sec:related}




Our analysis connects three strands of work on discrete evaluation, test-time selection, and inference-time allocation.

\paragraph{Discrete judges and score resolution.}
Coarse LLM-judge ratings produce frequent ties
\citep{rewardbench2,zheng2023judging,landesberg2026bon}, and
\citet{landesberg2026bon} show that global correlation can overstate
within-prompt selection quality. Rating-token probabilities can sometimes
recover finer-grained scores \citep{liu2023geval,trustjudge2025}, but are not
universally available. We instead study the setting in which judge scores
remain discrete and ask how that discretisation affects selection.

\paragraph{quantization and selection limits.}
Classical quantizer design studies threshold placement for detection
\citep{tsitsiklis1993extremal,nguyen2008quantization}, whereas our setting
concerns selection from multiple candidates. Existing best-of-$N$ analyses
generally assume continuous rewards
\citep{halder2026demystifying,huang2025bon,sriraman2026revisiting}, while
other work identifies limitations arising from generator coverage and
correlated samples \citep{brown2024monkeys,bay2026ceilings}. Our results
identify a complementary ceiling induced by discrete scores and characterize
when intermediate rubric levels affect selection.

\paragraph{Judge-budget allocation.}
MBR decoding selects candidates using expected utility against sampled
references \citep{kumar2004mbr,bertsch2023mbr,wu2025mbr}, while efficient
approximations and adaptive allocation reduce evaluation costs
\citep{cheng2023faster,karnin2013almost}. Rather than introducing another
allocation algorithm, we study how scoring thresholds and repeated judgments
jointly determine selection quality under a fixed evaluation budget.

\section{Setting}\label{sec:setting}

For a given prompt, we sample $N$ candidate responses $y_1,\ldots,y_N$ independently from a generator. Each candidate has an underlying quality $Q_i \in \mathbb{R}$, representing its value under the downstream evaluation criterion. A judge assigns each candidate a score from a finite set of ordered levels.

We allow each candidate to be evaluated $m$ times and denote its average score by $\bar{S}_i$. The selected candidate is
\[
\hat{i} = \arg\max_{1 \leq i \leq N} \bar{S}_i,
\]
with ties broken uniformly at random. Our analysis assumes that the pairs $(Q_i,\bar{S}_i)$ are independent and identically distributed across candidates, and that tie-breaking is independent of their underlying quality conditional on the observed scores.

We consider a fixed budget of $B=Nm$ judge calls. This formulation captures the trade-off between evaluating more candidates and obtaining more judgments per candidate. Best-of-$N$ corresponds to $m=1$, whereas a minimum Bayes risk (MBR)-inspired allocation uses $m \approx N$, resulting in approximately quadratic evaluation cost. We focus on judging costs and discuss the additional cost of candidate generation in Appendix~\ref{app:twocost}.

\section{What selection reads}\label{sec:exact}

We begin by characterizing the expected quality of the candidate selected by a discrete judge. 
Let \((Q,\bar S)\) denote a generic candidate-score pair.
Let the averaged judge score $\bar{S}$ take values $s_0 < \cdots < s_M$, with probabilities $\pi_j = P(\bar{S}=s_j)$ and cumulative probabilities $F_j = \sum_{l\leq j}\pi_l$, where $F_{-1}=0$. Define $\mu_j = \mathbb{E}[Q\mid \bar{S}=s_j]$ as the expected quality of candidates receiving score $s_j$. We assume these conditional expectations are finite and write $q=\pi_M$ for the probability of receiving the highest score.

\begin{theorem}[Exact discrete selection]
\label{thm:exact}
For $N$ independent and identically distributed candidates, with ties broken uniformly at random,
\begin{equation}
\mathbb{E}[Q_{\hat{i}}]
=
\sum_{j=0}^{M}
\left(F_j^N-F_{j-1}^N\right)\mu_j.
\label{eq:exact}
\end{equation}
This result requires no distributional assumptions on candidate quality or the judge's scoring function.
\end{theorem}

The expression has a straightforward interpretation. The term $F_j^N-F_{j-1}^N$ is the probability that the highest score observed among the $N$ candidates is $s_j$. Conditional on this event, the selected candidate has expected quality $\mu_j$. Expected selection quality is therefore determined by which score levels the candidate pool reaches and the quality associated with each level.

An immediate consequence is that increasing the candidate pool cannot indefinitely improve selection quality when scores are discrete.

\begin{corollary}[Selection ceiling]
\label{cor:ceiling}
As $N\rightarrow\infty$,
\begin{equation}
\mathbb{E}[Q_{\hat{i}}]\rightarrow\mu_M,
\end{equation}
with
\begin{equation}
\left|\mu_M-\mathbb{E}[Q_{\hat{i}}]\right|
\leq
\left(\max_j\mu_j-\min_j\mu_j\right)(1-q)^N.
\label{eq:ceiling}
\end{equation}
If the conditional quality means are nondecreasing across score levels, expected selection quality approaches this limit monotonically.
\end{corollary}



The ceiling depends on the expected quality of candidates receiving the highest score, while the probability $q$ determines how quickly it is approached. Once the candidate pool almost always contains at least one candidate with the maximum score, additional candidates provide little benefit because the judge cannot distinguish among those receiving that score. If higher scores do not consistently indicate higher quality, increasing the pool may even reduce expected selection quality.

Writing $R=\max_j\mu_j-\min_j\mu_j$, Equation~\ref{eq:ceiling} also gives a sufficient candidate-pool size for approaching the ceiling. To guarantee
\[
\left|\mu_M-\mathbb{E}[Q_{\hat{i}}]\right|\leq\varepsilon,
\]
it suffices that
\[
N\geq\frac{\log(R/\varepsilon)}{-\log(1-q)}.
\]
For small $q$, this is approximately $N\gtrsim q^{-1}\log(R/\varepsilon)$, showing that the pool size required to approach the ceiling grows on the order of $1/q$ up to a logarithmic factor.

These observations identify two important properties of a discrete scoring system: the frequency of its maximum score and the expected quality of candidates receiving it. We next establish that the resulting limitation cannot be overcome by changing the selection rule without obtaining additional information.

\begin{proposition}[Information limit]
\label{prop:info}
Let $\delta$ be any deterministic or randomized selection rule that uses only the observed score vector $(\bar{S}_1,\ldots,\bar{S}_N)$. Then
\begin{equation}
\mathbb{E}[Q_\delta]\leq\max_j\mu_j.
\end{equation}
\end{proposition}

Thus, when the highest score also has the largest conditional quality, $\mu_M$ is an upper bound for any selection rule using only the observed scores.

\paragraph{Repeated judgments.}
One way to obtain additional information is to evaluate each candidate multiple times. 
We examine this option using an ordinal threshold model, where \(Z\) is a candidate’s latent score and \(\varepsilon\) is independent judgment noise. Each judgment applies thresholds \(t_1<\cdots<t_{K-1}\) to \(Z+\varepsilon\). For fixed \(Z=z\), let
\[
p(z)=\mathbb P(z+\varepsilon>t_{K-1}),
\]
the probability of assigning the highest score.

\begin{proposition}[Effect of repeated judgments]
\label{prop:monotone}
With $m$ independent judgments per candidate, the probability of obtaining the highest averaged score is
\begin{equation}
q(m)=\mathbb{E}[p(Z)^m].
\end{equation}
This probability decreases with $m$, while the conditional distribution of $Z$ among candidates attaining the highest score increases in the likelihood-ratio order. Consequently, $\mu_M(m)$ is nondecreasing whenever $\mathbb{E}[Q\mid Z]$ is nondecreasing.
\end{proposition}


Repeated judgments make the highest score harder to attain, but candidates that do attain it tend to have higher underlying quality. Thus, repetition raises the selection ceiling while reducing the probability of reaching it. In our reference configuration, increasing $m$ from $1$ to $32$ raises the ceiling from $0.72$ to $2.94$ while reducing top-score frequency by a factor of $365$.

\paragraph{When do additional rubric levels matter?}
We now consider the number of levels in the scoring rubric. Under the threshold model, with one judgment per candidate, the probability and expected quality associated with the highest score depend only on its threshold. Two rubrics sharing this threshold therefore have the same selection ceiling, regardless of how many intermediate levels they contain.

\begin{corollary}[Value of intermediate score levels]
\label{cor:kfree}
Consider two ordinal scoring rubrics, $A$ and $B$, with one judgment per candidate and the same highest-score threshold. Let $R_A$ and $R_B$ denote their respective ranges of conditional quality means. Their expected selection qualities satisfy
\begin{equation}
\left|
\mathbb{E}[Q_{\hat{i},A}]
-
\mathbb{E}[Q_{\hat{i},B}]
\right|
\leq
(R_A+R_B)(1-q)^N.
\end{equation}
\end{corollary}



The result explains when additional rubric levels are useful. The probability that at least one candidate receives the highest score is $1-(1-q)^N$. When this probability is close to one, selection rarely uses intermediate levels, so rubrics sharing the same highest-score threshold perform similarly. When the highest score is rarely reached, intermediate levels become important because they preserve distinctions among the remaining candidates. The quantity $Nq$, the expected number of top-scoring candidates, provides an observable diagnostic of this relationship and motivates the rubric-design and budget-allocation analysis that follows.

\section{Rubric Design and Budget Allocation}
\label{sec:allocation}

The preceding analysis identifies two quantities that govern selection with discrete scores: the probability of receiving the highest score and the expected quality of candidates that receive it. We now examine how rubric design and repeated judgments affect these quantities under a fixed computational budget.

Let $B=Nm$ denote the total number of judge calls, where $N$ is the number of candidates and $m$ is the number of judgments per candidate. Substituting $N=B/m$ into Equation~\ref{eq:exact} gives the expected selection quality for a given allocation:
\begin{equation}
G(m)=
\sum_{j=0}^{M}
\left[
F_j(m)^{B/m}
-
F_{j-1}(m)^{B/m}
\right]\mu_j(m).
\label{eq:alloc}
\end{equation}

Increasing $m$ provides more information about each candidate but reduces the number of candidates that can be evaluated. It also changes the score distribution: the highest averaged score becomes harder to obtain, while candidates that attain it tend to have higher underlying quality. The optimal allocation therefore depends on how quickly the quality of the highest-scoring group improves relative to the reduction in its probability of being reached.

\subsection{Threshold Adjustment and Repeated Judgments}

One way to make the highest score more selective is to increase the threshold required to obtain it. Alternatively, the judge can evaluate each candidate multiple times, with the highest averaged score awarded only when every judgment reaches the highest level. Both approaches reduce the frequency of the highest score, but they do not provide equivalent information.

Under the ordinal threshold model introduced in Section~\ref{sec:exact}, repeated judgments provide a stronger distinction between candidates than raising the threshold of a single judgment to achieve the same selectivity.

\begin{proposition}[Replication versus threshold adjustment]
\label{prop:frontier}
Assume Gaussian judgment noise with scale $\sigma$, and let
\[
p_a(z)=\Phi\left(\frac{z-a}{\sigma}\right).
\]
For a threshold $t$ and $m\geq 2$ judgments, consider a higher single-judgment threshold $s>t$ chosen so that both procedures have the same top-score probability:
\begin{equation}
\mathbb{E}[p_t(Z)^m]
=
\mathbb{E}[p_s(Z)]
=
q.
\end{equation}
If $\mathbb{E}[Q\mid Z]$ is nondecreasing, then
\begin{equation}
\frac{\mathbb{E}[Qp_t(Z)^m]}{q}
\geq
\frac{\mathbb{E}[Qp_s(Z)]}{q}.
\end{equation}
\end{proposition}




At matched selectivity, repeated judgments therefore achieve a selection ceiling at least as high as that obtained by raising the threshold of a single judgment. This advantage comes at additional computational cost: repetition requires $m$ judge calls per candidate, reducing the number of candidates that can be evaluated under a fixed budget. Appendix~\ref{app:rate} compares the two design frontiers.

\subsection{Allocation Under a Fixed Budget}





Although repeated judgments improve the selection ceiling at matched selectivity, this does not necessarily translate into better selection performance under a fixed budget. Increasing the number of judgments reduces the candidate pool, making the higher ceiling more difficult to reach. The optimal allocation must balance these competing effects.

Using the exact objective in Equation~\ref{eq:alloc}, we evaluate this trade-off numerically for the reference configuration. The selection ceiling increases only gradually with the number of repeated judgments, while the number of candidates required to reach it grows much more quickly. Repetition can therefore improve discrimination while simultaneously making the improved ceiling harder to attain.

Numerical optimization gives $m^\star \propto B^{0.33}$ in this configuration, below the $m\approx\sqrt{B}$ allocation associated with the MBR-inspired baseline. Allocating too many judgments per candidate can therefore produce a high-quality top category that the available candidate pool is unlikely to reach.

These numerical findings are specific to the reference configuration and should not be interpreted as a general allocation law. They instead illustrate why the optimal number of judgments depends jointly on the scoring rubric, candidate pool size, and total evaluation budget.

Continuous-score allocation provides a useful contrast. Its selection-intensity approximation grows with $N$, whereas a discrete judge cannot distinguish candidates tied at the highest score. Applying the resulting allocation rule to ordinal judges performs worse than the MBR-inspired baseline in our experiments. Moreover, recovery relative to oracle selection does not adequately compare different candidate pool sizes under a fixed budget. We therefore optimise expected selected quality directly. The continuous-model derivation, experimental comparison, and recovery argument are provided in Appendices~\ref{app:cont} and~\ref{app:recovery}.

\section{Experiments}\label{sec:sim}

We test the $Nq$ transition and its robustness, compare rubric-selection criteria and budget allocations, and examine calibration without quality labels.

\paragraph{Experimental setup.}

We model each candidate as having a latent quality $Q\sim\mathcal N(0,1)$. To allow the judge to respond to factors other than quality, we introduce a correlated typicality variable
$T=\rho Q+\sqrt{1-\rho^2}W$, where $W\sim\mathcal N(0,1)$ is independent of $Q$. The judge's latent population score is then
$Z=g(\alpha Q+\beta T)$, so $\alpha$ controls sensitivity to quality and $\beta$ controls sensitivity to typicality. Each judgment observes $Z$ with independent Gaussian noise and returns
$\operatorname{quantize}_K(Z+\sigma\varepsilon)$, where $\varepsilon\sim\mathcal N(0,1)$. The quantization function maps the noisy score to one of $K$ ordered levels according to fixed thresholds.


Unless stated otherwise, we use $\rho=0.3$, $\alpha=1$, $\beta=0.4$, $\sigma=1.5$, and $g$ equal to the identity function. The reference judge has five score levels with thresholds $(-1.2,-0.4,0.4,1.2)$. Under this configuration, $\operatorname{Var}(Z)=1.4$ and $\mathbb E[Q\mid Z=z]=0.8z$.

For the budget-allocation experiments, we consider eight configurations spanning different score resolutions, judgment-noise levels, and relationships between latent quality and typicality. We evaluate each configuration at budgets $B\in\{256,1024,4096\}$, giving 24 experimental conditions. For each condition, an oracle searches over all admissible values of $m$ using ground-truth quality, which is unavailable to the evaluated selection procedures. Population quantities are computed using exact numerical integration, while Monte Carlo simulation is used to evaluate finite-sample behavior. 

\subsection{Top-Score Selectivity and Rubric Granularity}

Our first experiment examines whether $Nq$ provides a useful diagnostic for when intermediate rubric levels improve selection. We compare two-level and twenty-level rubrics sharing the same highest-score threshold while varying both the candidate pool size and the probability of receiving the highest score.

\begin{figure}[t]
\centering
\begin{tikzpicture}
\begin{axis}[
  paperaxis, width=0.99\columnwidth, height=4.6cm,
  xlabel={$Nq$, expected number of candidates clearing the bar},
  ylabel={spread between $K{=}2$ and $K{=}20$ (sd)},
  xmin=-1.38, xmax=1.30, ymin=-0.06, ymax=2.12,
  xtick={-1,0,1}, xticklabels={$0.1$,$1$,$10$},
  ytick={0,0.5,1,1.5,2},
]
\addplot[draw=none, fill=okgrey!16, forget plot]
  coordinates {(-0.267,-0.06)(-0.161,-0.06)(-0.161,2.12)(-0.267,2.12)} \closedcycle;
\addplot[okgrey!70] coordinates
  {(-1.319,0.952)(-0.986,0.878)(-0.680,0.760)(-0.401,0.595)(-0.148,0.401)(0.079,0.219)(0.281,0.090)(0.459,0.026)(0.613,0.005)(0.803,0.000)};
\addplot[oksky] coordinates
  {(-1.317,1.272)(-0.939,1.165)(-0.589,0.976)(-0.266,0.697)(0.030,0.381)(0.299,0.136)(0.542,0.026)(0.760,0.002)(0.953,0.000)};
\addplot[okgreen] coordinates
  {(-1.333,1.545)(-0.914,1.408)(-0.522,1.142)(-0.158,0.733)(0.178,0.303)(0.487,0.057)(0.770,0.003)(1.026,0.000)};
\addplot[okorange] coordinates
  {(-1.295,1.770)(-0.840,1.585)(-0.414,1.209)(-0.015,0.645)(0.355,0.164)(0.698,0.010)(1.015,0.000)};
\addplot[okvermillion] coordinates
  {(-1.238,1.963)(-0.752,1.714)(-0.294,1.192)(0.136,0.480)(0.538,0.055)(0.912,0.000)};
\addplot[only marks, mark=*, mark size=1.6, black, forget plot] coordinates
  {(-0.267,0.496)(-0.230,0.660)(-0.209,0.798)(-0.195,0.917)(-0.161,0.982)};
\node[font=\scriptsize, okgrey!95, anchor=south, align=center] at (axis cs:-0.214,2.14)
  {half-height: $Nq=0.54$--$0.69$};
\draw[okgrey!85, line width=0.5pt, {Stealth[length=3pt]}-{Stealth[length=3pt]}]
  (axis cs:-1.345,0.95) -- (axis cs:-1.345,1.96);
\node[font=\scriptsize, okvermillion, anchor=west] at (axis cs:-1.24,2.04) {$N{=}4096$};
\node[font=\scriptsize, okgrey!85, anchor=west] at (axis cs:-1.24,0.62) {$N{=}16$};
\end{axis}
\end{tikzpicture}
\caption{\textbf{$Nq$ aligns the transition location, not its magnitude.} Difference in expected selected quality between two- and twenty-level grids sharing a top threshold. Across $N=16$--$4096$, the curve heights differ, but the half-height crossings remain between $Nq=0.54$ and $0.69$. Below this range, lower levels matter; above it, selection is governed mainly by the top threshold.}
\label{fig:collapse}
\end{figure}
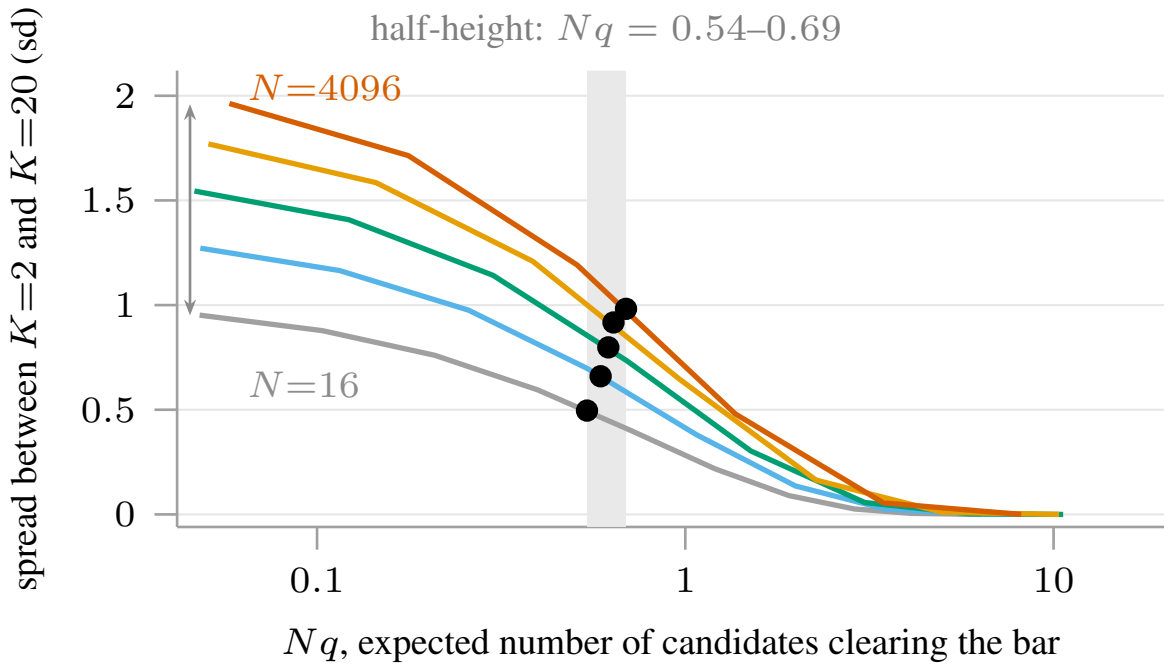

Figure~\ref{fig:collapse} shows that the transition occurs at approximately the same value of $Nq$ across candidate pool sizes ranging from $16$ to $4096$. The half-height points fall between $Nq=0.54$ and $Nq=0.69$. When the highest score is frequently reached, the two rubrics achieve nearly identical selection quality. When it is rarely reached, the additional levels of the twenty-level rubric provide substantial benefits.

Importantly, $Nq$ provides a common scale for the location of the transition, but not the magnitude of the performance difference. The benefit of additional rubric levels increases with candidate pool size in this experiment. These findings support Corollary~\ref{cor:kfree} and clarify the relationship between top-score selectivity and rubric granularity.

\subsection{Robustness to Model Assumptions}

The relationship between top-score selectivity and rubric granularity remains qualitatively stable under the tested departures from the reference threshold model, including heteroskedastic noise, non-monotone quality relationships, and unused middle score levels. Across these settings, the two rubrics agree exactly or approximately once the highest score is reached frequently. Additional distributional and judge-response checks likewise recover the exact selection formula and saturation behavior predicted by the theory (Appendix~\ref{app:distfree}).

Candidate dependence has a larger effect on the quantitative predictions. With candidate correlations $\rho_{\mathrm{cand}}\in\{0,0.3,0.6\}$, the difference between the two grids remains below $0.004$ above the transition. However, at $\rho_{\mathrm{cand}}=0.3$ and $0.6$, the two-level rubric achieves selected qualities of $0.554$ and $0.347$, compared with the independent-candidate prediction of $0.725$. Thus, the qualitative selectivity-granularity pattern persists, but the independent-candidate formula no longer provides accurate point predictions under correlation. Appendix~\ref{app:robustness} reports the remaining results. These simulations show that candidate dependence can produce discrepancies in the same direction as those observed with real judges, but they do not establish it as the cause of the differences reported in Section~\ref{sec:llmexp}.

\subsection{Rubric Selection and Budget Allocation}

\paragraph{Inter-judge agreement.}
Rubric granularity is often evaluated using inter-judge agreement, although agreement does not necessarily reflect the quality of the resulting selection. We compare raw agreement, Cohen's $\kappa$, and quadratic-weighted $\kappa$ across scoring scales.

As the number of score levels increases from $K=2$ to $K=20$, raw agreement between independent judgments decreases from $0.63$ to $0.09$, while expected selected quality increases from $0.47$ to $1.09$. Raw agreement and Cohen's $\kappa$ both rank the evaluated rubrics in exactly the opposite order of selection quality, with Spearman correlations of $-1.00$. In contrast, quadratic-weighted $\kappa$ produces a correlation of $+1.00$.

Thus, unweighted agreement can favor coarse grids that lose selection-relevant distinctions, whereas ordinal-weighted agreement tracks selection quality here. Section~\ref{sec:llmexp} tests this on real judges.

\paragraph{Comparison with Best-of-$N$ and MBR.}
We next examine whether conventional judging allocations remain effective when rubric design is taken into account. Across the 24 budget conditions, the MBR-inspired allocation assigns more judgments per candidate than the oracle allocation in 21 conditions. Where over-allocation occurs, its median magnitude is a factor of four.

To separate the effect of budget allocation from rubric design, we compare Best-of-$N$ and MBR under both their default scoring grids and grids selected through the same oracle search over rubric granularity and thresholds. Table~\ref{tab:alloc_compare} reports results for $B=256$, normalized by the performance of the oracle design.

\begin{table}[t]
\centering
\caption{Selection performance at $B=256$, expressed as a fraction of the oracle design. Both allocation strategies receive the same oracle search over rubric granularity and thresholds.}
\label{tab:alloc_compare}
\small
\setlength{\tabcolsep}{6pt}
\begin{tabular}{@{}l S[table-format=1.3] S[table-format=1.3]@{}}
\toprule
& \multicolumn{2}{c}{Fraction of oracle performance}\\
\cmidrule(l){2-3}
{Allocation} & {Default grid} & {Oracle-tuned grid}\\
\midrule
MBR ($m=\sqrt{B}$) & 0.833 & 0.852\\
Best-of-$N$ ($m=1$) & 0.387 & \bfseries 0.880\\
\bottomrule
\end{tabular}
\end{table}

With its default grid, Best-of-$N$ achieves $0.387$ of oracle performance, compared with $0.833$ for MBR. After rubric optimization, however, Best-of-$N$ reaches $0.880$, compared with $0.852$ for the corresponding MBR allocation. The improvement indicates that the default rubric accounts for a substantial part of the initial performance difference.

This comparison demonstrates the importance of evaluating scoring design and computational allocation jointly. Under the conditions examined, a carefully selected threshold allows single-judgment selection to outperform the MBR-inspired allocation. This result does not establish that Best-of-$N$ generally outperforms MBR, but shows that conclusions drawn from fixed, untuned scoring grids may be misleading.

\subsection{Limits of Score-Based Selection}

\paragraph{Calibration without quality labels.}
We evaluate the label-free rule of Appendix~\ref{app:psi} over 210 designs. Across 20 seeds, it achieves $0.851$ and $0.847$ of oracle quality using 16 and 64 calibration prompts, respectively, with an overall range of $[0.623,0.880]$. Both means approach grid-tuned MBR ($0.852$) and exceed untuned best-of-$N$ ($0.387$), but variability across seeds prevents a clear advantage over MBR. The limitation is informational: score frequencies reveal selectivity but not the quality of candidates receiving each score. Calibration also incurs substantial judging costs; Appendix~\ref{app:psi} gives the cost calculation and procedure.

\paragraph{Selection beyond the discrete-score limit.}
Proposition~\ref{prop:info} establishes that selection based solely on a fixed set of discrete scores cannot recover distinctions that those scores do not preserve. We examine this limitation by comparing uniform judging with methods that obtain additional information through repeated evaluation, pairwise comparisons, or a continuous tie-breaking signal.

In our simulations, methods that obtain additional information can improve upon selection using the original discrete scores. These findings illustrate the distinction between increasing the number of candidates and obtaining additional information about promising candidates. Appendix~\ref{app:sota} reports the complete comparison, including the different computational assumptions and the effects of oracle-tuned parameters.

\section{Evidence from LLM Judges}\label{sec:llmexp}


We evaluate the theoretical findings using Llama-3.1-8B-Instruct as the candidate generator \citep{grattafiori2024llama3herdmodels} and four judge configurations based on two model backbones: Gemini 3.6 Flash \citep{googledeepmind_gemini} and GPT-4o-mini \citep{openai2024gpt4ocard}. GPT-4o-mini is used as a general-purpose judge in both reference-free and reference-based modes and as a binary verifier, while Gemini 3.6 Flash provides the fourth judge configuration. All models are queried through the OpenRouter API. For the open-ended task, response quality is measured by a held-out oracle judge, Claude Sonnet 4.6 \citep{anthropic2026claudesonnet46}, which is not used as one of the four evaluated judges. The experiments cover GSM8K \citep{cobbe2021trainingverifierssolvemath} and an open-ended generation task based on the AlpacaEval instruction set \citep{dubois2025lengthcontrolledalpacaevalsimpleway}.

\paragraph{Selection saturation.}
Selected quality shows diminishing returns as the candidate pool grows on both tasks, which is consistent with the saturation behavior predicted by Corollary~\ref{cor:ceiling}. This pattern by itself does not show that score discretization is the cause, since limited candidate diversity or answer coverage can lead to similar behavior.

The theoretical predictions are also only partly matched quantitatively. On GSM8K, observed selection quality is approximately $0.06$ below the prediction of Theorem~\ref{thm:exact}, compared with an overall measured improvement of approximately $0.08$ across the evaluated pool sizes (Figure~\ref{fig:saturation}). One possible source of this gap is dependence among candidates generated for the same prompt, which violates the independent-candidate assumption used in the theory. Our simulations show that correlation can produce discrepancies in the same direction, although they do not establish that this is what causes the gap observed here.

\paragraph{Effect of score granularity.}
To isolate the effect of scoring resolution, we hold the generator, candidate pools, prompts, and evaluator fixed while requantizing the evaluator's outputs to $2$, $3$, $5$, $10$, and $100$ levels. This changes only the scoring grid and does not require additional judgments.

On GSM8K, the selection curves separate as score resolution increases, with finer grids achieving higher selected quality as the highest score becomes less frequent. The same pattern is not clearly visible on the open-ended task (Figure~\ref{fig:granularity}). The experiment therefore shows a clear effect of score granularity on GSM8K, but not consistently across both tasks.

There are two important caveats. First, even the $100$-level GSM8K configuration assigns the highest score frequently ($q=0.515$), so it should not be treated as an approximation to unrestricted continuous scoring. Second, the open-ended saturation point of $N=1024$ reported in Table~\ref{tab:granularity} is extrapolated beyond the largest candidate pool we evaluated rather than directly observed.

The GSM8K result is consistent with the controlled discretisation experiment of \citet{landesberg2026bon}, which also finds that finer score resolution can improve selection.

\paragraph{Inter-judge agreement and selection quality.}
We next ask whether conventional agreement metrics are useful for choosing rubric granularity. Using the cached judgments from the preceding experiment, we compute raw agreement, Cohen's $\kappa$, and quadratic-weighted $\kappa$ between two independent evaluations of the same candidates, then compare the resulting rankings of the five scoring grids with their selection performance.

On GSM8K, raw agreement ranks the scoring grids in exactly the opposite order of selection quality, with a Spearman correlation of $-1.00$. Cohen's $\kappa$ gives a correlation of $-0.90$, while quadratic-weighted $\kappa$ gives $+1.00$. The open-ended task shows the same overall pattern: raw agreement and Cohen's $\kappa$ both have correlations of $-1.00$, whereas quadratic-weighted $\kappa$ again gives $+1.00$.

Across both tasks, these results suggest that unweighted agreement can be a poor guide to rubric choice when the objective is selection quality, while an ordinally weighted measure is more informative in this setting.

\paragraph{Top-score selectivity and rubric strictness.}
The theoretical analysis suggests that $Nq$ can indicate when selection becomes constrained by the highest score. Table~\ref{tab:e6wild} provides an exploratory comparison across four open-ended judges whose top-score frequencies differ by roughly a factor of $15$. At their observed saturation points, the corresponding values of $Nq$ range from $3.9$ to $5.5$. This pattern is consistent with the theory, although the comparison involves only four judges and does not isolate top-score selectivity from other differences between them.

To examine this effect more directly, we vary the strictness of the scoring instructions while holding the judge, candidate pool, prompts, and evaluated pool sizes fixed. The three rubrics differ only in the requirements for awarding the highest score (exact prompts in Appendix~\ref{app:rubrics}). Their estimated top-score frequencies are $0.768$ for the lenient rubric, $0.497$ for the moderate rubric, and $0.111$ for the strict rubric.

\begin{figure}[t]
\centering
\includegraphics[width=0.75\linewidth]{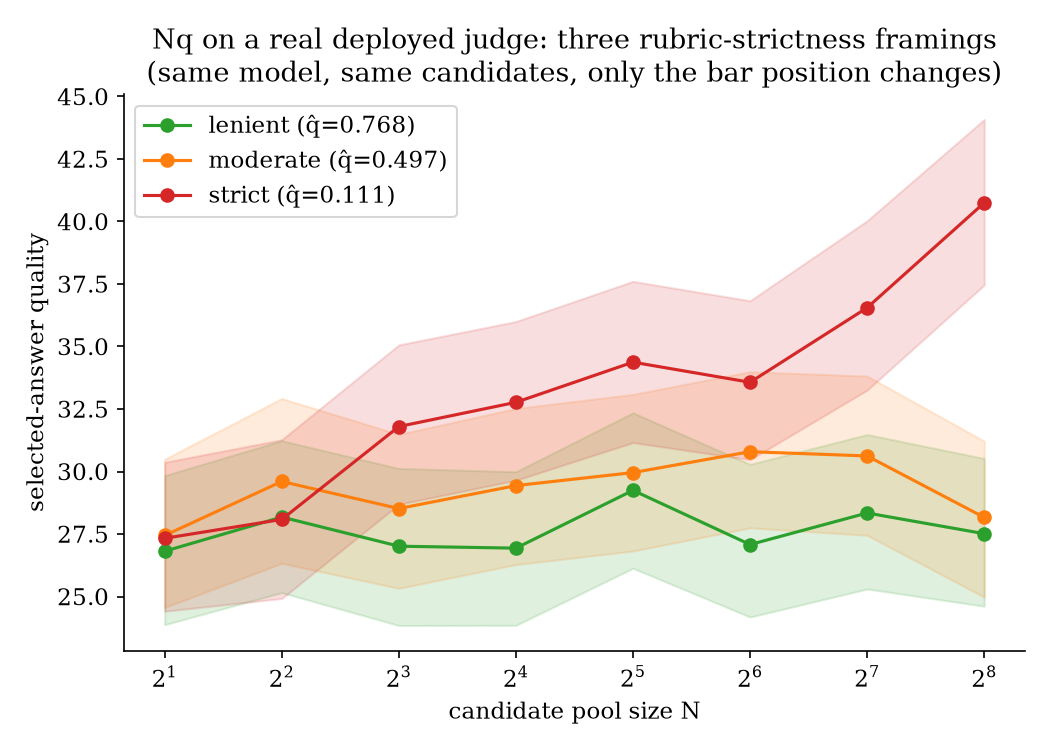}
\caption{Effect of rubric strictness on selection quality for an open-ended task. The lenient, moderate, and strict rubrics are evaluated using the same judge and candidate pool, with only the requirements for awarding the highest score changed. The corresponding estimated top-score frequencies are $0.768$, $0.497$, and $0.111$.}
\label{fig:nq_bar_sweep}
\end{figure}

Figure~\ref{fig:nq_bar_sweep} shows a clear effect of rubric strictness on how selection quality scales with candidate pool size. From $N=2$ to $N=256$, the lenient and moderate rubrics improve by $0.70$ and $0.72$, respectively, whereas the strict rubric improves by $13.42$ and shows no clear plateau. Because the underlying judge and candidate pool are unchanged, these differences can be attributed to the change in scoring instructions.

At first, the strict rubric appears inconsistent with the pooled estimate $\hat q=0.111$, which would imply about 28 top-scoring candidates at $N=256$ under the independent-candidate model. The prompt-level scores tell a different story. Across the 20 prompts, the median top-score frequency is $0.057$; ten prompts fall below $1/16$, five fall below $1/64$, and one prompt never receives the highest score among its cached candidates. Pooling across prompts therefore masks cases in which the highest score remains difficult to reach.

We then compute expected selection quality separately for each prompt using its empirical score distribution and cached candidate qualities. Since candidates are sampled without replacement from finite pools, the calculation uses exact finite-pool selection probabilities before averaging across prompts. For the strict rubric, the predicted improvement from $N=2$ to $N=256$ is $10.82$, compared with an observed improvement of $13.42$. For the lenient and moderate rubrics, the corresponding predictions are $0.24$ and $1.97$, compared with observed improvements of $0.70$ and $0.72$.

These prompt-specific calculations recover the main qualitative pattern: lenient scoring saturates quickly, moderate scoring approaches a plateau, and strict scoring continues to benefit from larger candidate pools. They also show why a pooled estimate of top-score frequency can be misleading. For heterogeneous prompt populations, aggregate $N\hat q$ may therefore be insufficient to characterize selection behavior, while prompt-conditioned score distributions provide a more informative view of saturation. The remaining quantitative gaps between predicted and observed improvements are left for further investigation.
\section{Limitations}\label{sec:limits}

Theorem~\ref{thm:exact} assumes i.i.d.\ candidates, and correlated candidate pools can yield substantially lower selection quality than its point predictions (Section~\ref{sec:sim}). Proposition~\ref{prop:monotone} and Corollary~\ref{cor:kfree} rely on an ordinal threshold response model, while Proposition~\ref{prop:frontier} additionally assumes Gaussian per-call noise. The budget-optimal replication rate is obtained numerically for the reference configuration rather than derived as a general allocation law (Appendix~\ref{app:rate}).

The label-free rule uses score frequencies but does not observe the quality associated with each score level, which limits how closely it can approximate the oracle design. Our simulations test the theory only under controlled departures from its assumptions, and the LLM experiments cover two tasks with limited quantitative agreement to the i.i.d.\ model. The strictness intervention also shows that pooled top-score frequency can mask substantial variation across prompts, so aggregate selectivity alone may be insufficient for heterogeneous prompt populations (Section~\ref{sec:llmexp}).

\section{Conclusion}

Selection with discrete judges differs fundamentally from selection with continuous scores. As the candidate pool grows, performance approaches a ceiling determined by the quality of candidates receiving the highest score, while the frequency of that score controls how quickly the ceiling is reached. Additional rubric levels provide little benefit when the highest score is common, but become important when it is difficult to attain. Our results also show that conventional unweighted inter-judge agreement can be a poor guide to rubric design, since higher agreement does not necessarily correspond to better selection.

These findings have two practical implications. First, adjusting the highest-score threshold should be considered before increasing the number of judge calls per candidate, which adds computational cost and reduces the number of candidates that can be evaluated. Second, top-score selectivity should be reported together with prompt-level variation when prompts are heterogeneous, since aggregate values can obscure where saturation actually occurs. Extending this analysis across a broader range of judges, tasks, and candidate distributions remains an important direction for future work.


\section*{AI use statement}
In this work, we used generative AI tools for developing the theoretical framing, and drafting parts of the
manuscript, including the literature review.
We have not used generative AI tools for collecting or fabricating any
reported experimental measurement: every simulation number is the output
of a released, deterministic or seeded script, and every LLM-judge number
is the output of a real API call executed by the authors. 

We have reviewed all AI-assisted work, and all citations were
checked against primary sources. We take responsibility for the final content of
this work, including text, claims, or artifacts produced with the aid of
generative AI.

\bibliographystyle{plainnat}


\section*{Checklist}

\begin{enumerate}

  \item For all models and algorithms presented, check if you include:
  \begin{enumerate}
    \item A clear description of the mathematical setting, assumptions, algorithm, and/or model. [Yes]

    The mathematical setting is defined in Section 3. The theoretical models and selection procedures are described in Sections 4--5 and the supplementary material.

    \item An analysis of the properties and complexity (time, space, sample size) of any algorithm. [Yes]

    Sections 3--4 characterize selection performance and the allocation of judge calls under a fixed computational budget. Calibration costs and the design-selection procedure are discussed in Appendices F and I.

    \item (Optional) Anonymized source code, with specification of all dependencies, including external libraries. [Yes - in abstract]
  \end{enumerate}

  \item For any theoretical claim, check if you include:
  \begin{enumerate}
    \item Statements of the full set of assumptions of all theoretical results. [Yes]

    The assumptions are stated alongside the theoretical results in Sections 3--5 and Appendix C.

    \item Complete proofs of all theoretical results. [Yes]

    Proofs are provided in Appendix A, with the continuous-score analysis developed in Appendix C.

    \item Clear explanations of any assumptions. [Yes]

    Sections 3--5 explain the modeling assumptions and their implications. Section 8 discusses their limitations.
  \end{enumerate}

  \item For all figures and tables that present empirical results, check if you include:
  \begin{enumerate}
    \item The code, data, and instructions needed to reproduce the main experimental results (either in the supplemental material or as a URL). [Yes - abstract]

    \item All the training details (e.g., data splits, hyperparameters, how they were chosen). [Yes]

    No models are trained specifically for this study. Section 6 reports the simulation configurations, and Section 7 and Appendix J describe the evaluation tasks, judges, and experimental settings.

    \item A clear definition of the specific measure or statistics and error bars (e.g., with respect to the random seed after running experiments multiple times). [Yes]

    Sections 6--7 and the supplementary material describe the evaluation measures. Simulation results report variability across random seeds, while the real-judge analyses report their corresponding experimental uncertainty.

    \item A description of the computing infrastructure used (e.g., type
of GPUs, internal cluster, or cloud provider).
[Yes] No GPUs or dedicated cloud compute were
used. Section~\ref{sec:sim}'s simulations are light-weight, each completing on a standard laptop-class CPU with no specialized hardware; Section~\ref{sec:llmexp}'s LLM-judge experiments
make API calls to third-party hosted models (named in
Section~\ref{sec:llmexp}) through OpenRouter.

  \end{enumerate}

  \item If you are using existing assets (e.g., code, data, models) or curating/releasing new assets, check if you include:
  \begin{enumerate}
    \item Citations of the creator If your work uses existing assets. [Yes]

    The paper cites the existing models, datasets, and relevant research used in the experiments.

    \item The license information of the assets, if applicable. [Not applicable]

    \item New assets either in the supplemental material or as a URL, if applicable. [Not applicable]

    \item Information about consent from data providers/curators. [Not Applicable]

    The study uses existing datasets, model outputs, and simulated data rather than collecting data directly from participants.

    \item Discussion of sensible content if applicable, e.g., personally identifiable information or offensive content. [Not Applicable]

    The research does not specifically investigate sensitive personal information or offensive content.
  \end{enumerate}

  \item If you used crowdsourcing or conducted research with human subjects, check if you include:
  \begin{enumerate}
    \item The full text of instructions given to participants and screenshots. [Not Applicable]

    \item Descriptions of potential participant risks, with links to Institutional Review Board (IRB) approvals if applicable. [Not Applicable]

    \item The estimated hourly wage paid to participants and the total amount spent on participant compensation. [Not Applicable]
  \end{enumerate}

\end{enumerate}

\clearpage
\appendix
\thispagestyle{empty}

\onecolumn
\aistatstitle{
Supplementary Materials}

\section{Proofs}\label{app:proofs}


\subsection*{Theorem~\ref{thm:exact}}
\begin{proof}
Let $J=\max\{j:\exists i,\ \bar S_i=s_j\}$ be the highest occupied atom. Since
candidates are i.i.d., $\mathbb{P}(J\le j)=F_j^N$, so
$\mathbb{P}(J=j)=F_j^N-F_{j-1}^N$. Condition on $J=j$ and on the set
$\mathcal{A}=\{i:\bar S_i=s_j\}$, which is nonempty. Tie-breaking is uniform on
$\mathcal{A}$ and independent of $Q$ given $\bar S$, and by independence across
candidates the scores of the other candidates carry no information about $Q_i$, so
$\mathbb{E}[Q_{\hat\imath}\mid J=j,\mathcal{A}]
=\tfrac{1}{|\mathcal{A}|}\sum_{i\in\mathcal{A}}\mathbb{E}[Q_i\mid\bar S_i=s_j]=\mu_j$.
Averaging over $\mathcal{A}$ and then over $J$ gives \eqref{eq:exact}.
\end{proof}

\subsection*{Corollary~\ref{cor:ceiling}}
\begin{proof}
Write $w_j(N)=F_j^N-F_{j-1}^N$, a probability distribution over $j$. Then
$\mu_M-\mathbb{E}[Q_{\hat\imath}]=\sum_{j<M}w_j(N)\,(\mu_M-\mu_j)$. Taking
absolute values, $|\mu_M-\mu_j|\le\max_l\mu_l-\min_l\mu_l$ for every $j$, so the
sum is bounded in modulus by $(\max_l\mu_l-\min_l\mu_l)\sum_{j<M}w_j(N)$, and
$\sum_{j<M}w_j(N)=F_{M-1}^N=(1-\pi_M)^N$ by telescoping, which gives
\eqref{eq:ceiling}. The absolute value is essential: without ordering
$\mathbb{E}[Q_{\hat\imath}]$ can exceed $\mu_M$, so bounding
$\mu_M-\mathbb{E}[Q_{\hat\imath}]$ alone would prove a one-sided statement. For monotonicity, $w(N)$ is
stochastically increasing in $N$: for each $j<M$, $F_j^N$ is decreasing in $N$
because $F_j<1$, so $\mathbb{P}(J\le j)$ decreases and weight shifts toward larger
$j$. Since $\mu_M-\mathbb{E}[Q_{\hat\imath}]=\mathbb{E}_{w(N)}[\mu_M-\mu_J]$ with
$\mu_M-\mu_j\ge0$ and nonincreasing in $j$ when the conditional means are ordered,
the expectation decreases in $N$. Nonnegativity of the gap is immediate from
$\mu_j\le\mu_M$.
\end{proof}

\subsection*{A five-level instance with unordered means}
Take the reference configuration of Section~\ref{sec:sim} at $m=1$, whose atoms carry masses
$(0.27,0.15,0.16,0.15,0.27)$ and conditional means
$(-0.73,-0.24,0.00,0.24,0.72)$. With the means in this order, \eqref{eq:exact}
gives $0.30,0.55,0.72,0.72,0.72,0.72$ as $N$ runs over $2,4,16,64,256,4096$:
monotone, saturating at the ceiling. Swapping the top two means, which is what a
judge whose highest level is not its most reliable produces, gives
$0.18,0.29,0.24,0.24,0.24,0.24$: the curve peaks at $N=4$ and then declines.
Granularity alone can make sampling anti-scale, with no reward hacking involved.

\subsection*{Proposition~\ref{prop:info}}
\begin{proof}
Let $\delta$ select index $i$ with probability $p_i(\bar S)$, where $\sum_i p_i=1$
and $p$ is measurable with respect to the score vector. Writing $j(i)$ for the atom
index of candidate $i$, independence across candidates gives
$\mathbb{E}[Q_i\mid\bar S_1,\dots,\bar S_N]=\mathbb{E}[Q_i\mid\bar S_i]=\mu_{j(i)}$.
Hence $\mathbb{E}[Q_\delta\mid\bar S]=\sum_i p_i(\bar S)\,\mu_{j(i)}\le\max_i\mu_{j(i)}
\le\max_j\mu_j$, and taking expectations gives the bound. For the optimality claim,
the pointwise maximum $\max_i\mu_{j(i)}$ is attained by any rule putting all its
mass on an $i$ maximizing $\mu_{j(i)}$. When $\mu_j$ is nondecreasing this is any
candidate in the highest occupied atom, which is what the argmax selects, so the
argmax attains the pointwise optimum for every realization of $\bar S$ and is
optimal in the class. 
Its unconditional value is $\sum_j(F_j^N-F_{j-1}^N)\mu_j$ by Theorem~\ref{thm:exact}, which is no greater than $\mu_M$ and converges to $\mu_M$ by Corollary~\ref{cor:ceiling}. The inequality is strict whenever some lower score level with positive probability has conditional mean strictly below $\mu_M$ and can be the highest occupied level.
This gives the optimality
claim referred to in Section~\ref{sec:exact}. Without the ordering the argmax is
not optimal: it targets the highest \emph{score}, not the highest conditional
mean, and a rule selecting the occupied atom with the largest $\mu_j$ strictly
improves on it.
\end{proof}

\subsection*{Proposition~\ref{prop:monotone}}
\begin{proof}
With $p_{K-1}(z)=\mathbb{P}(z+\varepsilon>t_{K-1})$, the event $\{\bar S_m=K-1\}$
is the event that all $m$ calls exceed $t_{K-1}$, of conditional probability
$p_{K-1}(z)^m$. Hence $\pi_M(m)=\mathbb{E}[p_{K-1}(Z)^m]$, decreasing in $m$ since
$p_{K-1}\le1$, and decaying geometrically when $p_{K-1}(Z)\le1-c$ almost surely
for some $c>0$. The posterior density of $Z$ given the event is proportional to
$p_{K-1}(z)^m f_Z(z)$; for $m'>m$ the ratio of the two posteriors is proportional
to $p_{K-1}(z)^{m'-m}$, increasing in $z$ because $p_{K-1}$ is increasing. The
posterior at $m'$ therefore dominates that at $m$ in the likelihood-ratio order,
hence in the usual stochastic order, so
$\mathbb{E}[Z\mid\bar S_{m'}=K-1]\ge\mathbb{E}[Z\mid\bar S_m=K-1]$. The same holds
for $Q$ whenever $\mathbb{E}[Q\mid Z]$ is nondecreasing, which holds under
Assumption~\ref{as:linear}.
\end{proof}

\subsection*{Proposition~\ref{prop:frontier}}
We first record why the usual argument is unavailable, then give the one that
works.

\paragraph{Likelihood-ratio dominance fails.} It would require
$p_t(z)^m/p_s(z)$ to be nondecreasing, that is $m\,h(u)\ge h(v)$ pointwise,
where $h=\varphi/\Phi$ is the reverse hazard rate, $u=(z-t)/\sigma$,
$v=(z-s)/\sigma$ and $u=v+\delta$ with $\delta=(s-t)/\sigma>0$. Since
$h(x)\sim\varphi(x)$ as $x\to\infty$, the ratio $h(v)/h(v+\delta)$ grows like
$\exp(\delta v+\delta^2/2)$ and is unbounded, so no finite $m$ satisfies the
inequality for all $z$. The ordering genuinely fails; a weaker one suffices.

\begin{lemma}\label{lem:cross}
$\log h$ is strictly concave on $\mathbb{R}$.
\end{lemma}
\begin{proof}
$(\log h)'(x)=-x-h(x)$, so $(\log h)''(x)=-1-h'(x)$. Differentiating
$h=\varphi/\Phi$ gives $h'=-h(h+x)$, whence
$(\log h)''(x)=-1+h(x)\big(h(x)+x\big)$. For $X\sim\mathcal{N}(0,1)$ truncated
to $\{X\le x\}$ one has $\mathbb{E}[X\mid X\le x]=-h(x)$ and
$\mathrm{Var}(X\mid X\le x)=1-h(x)(h(x)+x)$. A nondegenerate truncated normal
has variance strictly between $0$ and $1$, so $0<h(x)(h(x)+x)<1$ and therefore
$(\log h)''(x)<0$ for every $x$.
\end{proof}

\begin{lemma}\label{lem:single}
$D(z):=p_t(z)^m-p_s(z)$ changes sign exactly once on $\mathbb{R}$, from negative
to positive.
\end{lemma}
\begin{proof}
$D$ and $\Delta:=m\log p_t-\log p_s$ have the same sign. With $u,v,\delta$ as
above, $\sigma\Delta'(z)=m\,h(u)-h(v)$, so $\Delta'(z)>0$ exactly when
$R(v):=h(v)/h(v+\delta)<m$. By Lemma~\ref{lem:cross}, $\log h$ is strictly
concave, so $(\log h)'$ is strictly decreasing and
$\frac{d}{dv}\log R(v)=(\log h)'(v)-(\log h)'(v+\delta)>0$: $R$ is strictly
increasing. As $v\to-\infty$, $h(x)\sim|x|$ gives $R\to1$; as $v\to\infty$,
$R\to\infty$. Hence for $m>1$ the equation $R(v)=m$ has exactly one root, and
$\Delta$ is strictly increasing before it and strictly decreasing after: $\Delta$
is strictly unimodal.

For the boundary values, as $z\to-\infty$, $\log\Phi(x)\sim-x^2/2$ gives
$\Delta\sim-\big(m(z-t)^2-(z-s)^2\big)/2\sigma^2\to-\infty$ because $m>1$. As
$z\to\infty$, writing $p_a=1-\bar\Phi((z-a)/\sigma)$ and expanding,
$D=\bar\Phi((z-s)/\sigma)-m\,\bar\Phi((z-t)/\sigma)+o(\cdot)$, and the ratio of
the two Gaussian tails diverges because $s>t$, so $D>0$ for all large $z$ and
$\Delta\to0^{+}$. A strictly unimodal function running from $-\infty$ up to its
maximum and then down to $0$ from above is negative before a single point and
positive after it.
\end{proof}

\begin{proof}[Proof of Proposition~\ref{prop:frontier}]
Let $F$ be the law of $Z$ and set $w_1=p_t^m$, $w_2=p_s$, so
$\int w_1\,dF=\int w_2\,dF=q$ by the matching of selectivities. Define
$G(z)=\int_{-\infty}^{z}(w_1-w_2)\,dF$. Then $G(-\infty)=0$ and $G(+\infty)=0$.
By Lemma~\ref{lem:single} the integrand is negative before the crossing point
$z^\star$ and positive after, so $G$ decreases on $(-\infty,z^\star)$ and
increases on $(z^\star,\infty)$; since both endpoint values are $0$, $G(z)\le0$
for every $z$.

Let $F_i(z)=\frac1q\int_{-\infty}^{z}w_i\,dF$ be the two tilted distributions,
both proper because $\int w_i\,dF=q$. Then $F_1(z)-F_2(z)=G(z)/q\le0$ for all
$z$, which is first-order stochastic dominance of $F_1$ over $F_2$. Hence
$\mathbb{E}_{F_1}[g]\ge\mathbb{E}_{F_2}[g]$ for every nondecreasing $g$. Taking
$g(z)=\mathbb{E}[Q\mid Z=z]$, which is nondecreasing by hypothesis, and using the
tower property together with $\varepsilon\perp(Q,Z)$ gives
$\mathbb{E}[Q\,p_t(Z)^m]/q\ge\mathbb{E}[Q\,p_s(Z)]/q$.
\end{proof}

\subsection*{Corollary~\ref{cor:kfree}}
\begin{proof}
Two claims: that $(q,\mu_M)$ depends on the grid only through $t_{K-1}$, and the
resulting bound between two grids.

For the first, work under the threshold model of
Proposition~\ref{prop:monotone} with $m=1$, so a call returns
$S=\sum_{k=1}^{K-1}\mathbf{1}[Z+\varepsilon>t_k]$ with
$t_1<\dots<t_{K-1}$. Since the thresholds are ordered, $S=K-1$ holds if and only
if $Z+\varepsilon$ exceeds every threshold, which by ordering is equivalent to
$Z+\varepsilon>t_{K-1}$ alone. Writing $p(z)=\mathbb{P}(z+\varepsilon>t_{K-1})$
and using $\varepsilon\perp(Q,Z)$,
\[
q=\mathbb{P}(S=K-1)=\mathbb{E}\big[\mathbb{P}(Z+\varepsilon>t_{K-1}\mid Z)\big]
 =\mathbb{E}[p(Z)],
\]
and, by the tower property applied to $Q$ and the conditional independence of the
event from $Q$ given $Z$,
\[
\mu_M=\mathbb{E}[Q\mid S=K-1]
 =\frac{\mathbb{E}\big[Q\,\mathbf{1}\{Z+\varepsilon>t_{K-1}\}\big]}
        {\mathbb{P}(Z+\varepsilon>t_{K-1})}
 =\frac{\mathbb{E}[Q\,p(Z)]}{\mathbb{E}[p(Z)]}.
\]
Neither expression involves $t_1,\dots,t_{K-2}$ or $K$, which proves the first
claim: the pair $(q,\mu_M)$ is a function of $t_{K-1}$ alone.

For the second, let $A$ and $B$ be grids with the same top threshold. By the
first part they share the same $q$ and the same $\mu_M$. Write $E_A$ and $E_B$
for the two values of \eqref{eq:exact} at pool size $N$, and $R_A,R_B$ for the
ranges $\max_j\mu_j-\min_j\mu_j$ of their conditional means. Applying
Corollary~\ref{cor:ceiling} separately to each grid gives
$|\mu_M-E_A|\le R_A(1-q)^N$ and $|\mu_M-E_B|\le R_B(1-q)^N$, where the same $q$
appears in both because the grids share it. The triangle inequality through the
common $\mu_M$ then gives
\[
|E_A-E_B|\;\le\;|E_A-\mu_M|+|\mu_M-E_B|\;\le\;(R_A+R_B)\,(1-q)^{N}.
\]
Both bounds hold for every $N$, and $(1-q)^N\to0$ since $q>0$, so the two grids
agree in the limit.
\end{proof}

\subsection*{Theorem~\ref{thm:cont}}
\begin{proof}
$(Q_i,\hat S_i)$ are i.i.d.\ and jointly normal, mean zero, with covariance
$c_\star$ and $\mathrm{Var}(\hat S)=v+\sigma^2/m$. Standardising
$\tilde S=\hat S/\sqrt{v+\sigma^2/m}$ gives $\mathrm{Corr}(Q,\tilde S)=r(m)$ and,
since $\hat\imath$ depends on $Q$ only through $\tilde S$,
$\mathbb{E}[Q_{\hat\imath}]=\mathbb{E}\big[\mathbb{E}[Q_{\hat\imath}\mid\tilde S]\big]
=r(m)\,\mathbb{E}[\max_i\tilde S_i]=r(m)a_N$. For the allocation, substitute
$u=\sigma^2/m$ into $F^2=c_\star^2\cdot2\log(Bu/\sigma^2)/(v+u)$; setting
$d\log F^2/du=0$ gives $(v+u)/u=\log(Bu/\sigma^2)$, that is
$\log(B/m)=1+\lambda m$. The left side is strictly decreasing and the right
strictly increasing in $m$, so the root is unique on $(0,B/e)$ and is the
maximiser. Substituting $m=\lambda^{-1}(\log B-L)$ gives
$L=1+\log\log B-\log\lambda+o(1)$, hence $m^\star/\log B\to\lambda^{-1}$.
\end{proof}


\section{How selectivity and the ceiling scale}\label{app:rate}

\begin{figure}[t]
\centering
\begin{tikzpicture}
\begin{axis}[
  paperaxis, width=0.99\columnwidth, height=4.6cm,
  xlabel={$1/q$, candidates drawn per one that clears the bar},
  ylabel={ceiling $\mu_M$ (sd)},
  xmin=0.24, xmax=4.15, ymin=0.30, ymax=3.72,
  xtick={1,2,3,4}, xticklabels={$10$,$10^{2}$,$10^{3}$,$10^{4}$},
  ytick={1,2,3},
]
\addplot[okgrey!75] coordinates
  {(0.301,0.468)(0.522,0.679)(0.831,0.916)(1.235,1.172)(1.741,1.440)(2.353,1.718)(3.074,2.001)(3.906,2.290)};
\addplot[okvermillion, mark=*, mark size=1.5] coordinates
  {(0.577,0.725)(0.939,1.126)(1.407,1.592)(1.951,2.071)(2.536,2.525)(3.139,2.941)(3.746,3.317)};
\draw[<->, okgrey!90, line width=0.6pt] (axis cs:1.951,1.539) -- (axis cs:1.951,2.071);
\addplot[only marks, mark=o, mark size=2.2, okgrey!90, forget plot] coordinates {(1.951,1.539)};
\node[font=\scriptsize, okgrey!95, anchor=north west] at (axis cs:2.02,1.44)
  {$+0.53$ for $8\times$ the calls};
\node[font=\scriptsize, okvermillion, anchor=south east] at (axis cs:3.82,3.32) {$m{=}64$};
\node[font=\scriptsize, okvermillion, anchor=north west] at (axis cs:0.60,0.66) {$m{=}1$};
\node[font=\scriptsize, okgrey!95, anchor=north east, align=right] at (axis cs:4.02,2.06)
  {raise the bar:\\free, $1$ call};
\node[font=\scriptsize, okvermillion, anchor=south east, align=right] at (axis cs:2.30,2.72)
  {replicate:\\$m$ calls};
\node[font=\scriptsize\itshape, okgrey!85, anchor=north west, align=left]
  at (axis cs:0.30,3.62) {adding levels:\\no movement};
\end{axis}
\end{tikzpicture}
\caption{\textbf{Three levers, two frontiers, and only one of them is free.}
Ceiling against the selectivity it is bought at, for the five-level judge.
Raising the top threshold (grey) walks along the lower frontier at one judge call
per candidate. Replicating calls (red) reaches a strictly higher ceiling at every
matched selectivity, but the marker spacing is the price: matching $1/q=89$ costs
one call by threshold and eight by replication, for $+0.53$. Adding score levels
moves along neither curve, since it changes neither coordinate
(Corollary~\ref{cor:kfree}). Under a budget $B=Nm$ the replication axis also
shrinks the pool, which is what makes the optimum interior.}
\label{fig:ceiling}
\end{figure}
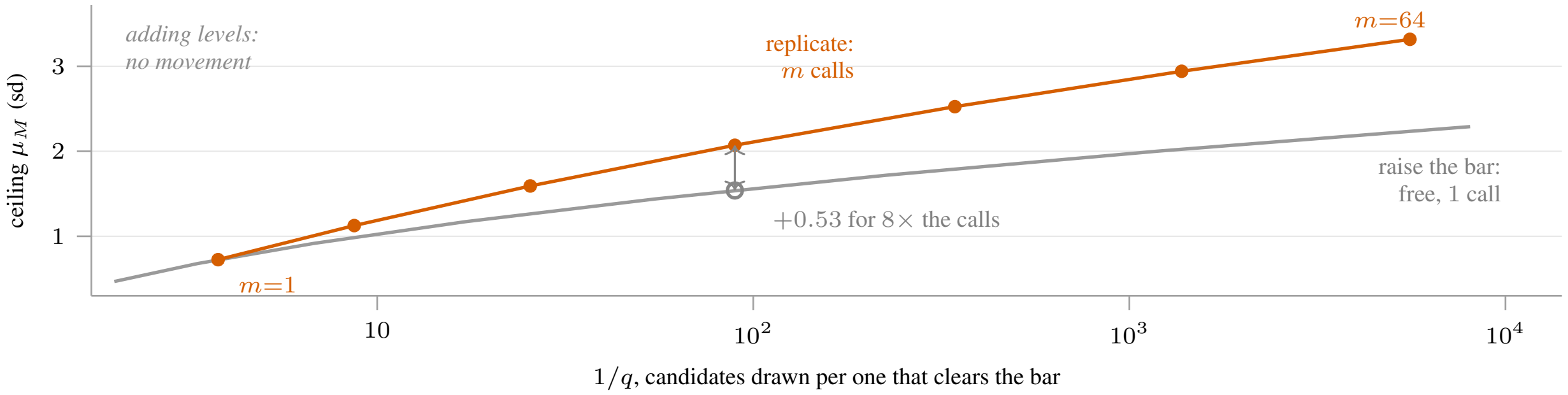

Figure~\ref{fig:ceiling} compares threshold adjustment with repeated judgments at matched top-score selectivity.

Proposition~\ref{prop:monotone} says $q(m)$ falls and $\mu_M(m)$ rises but not
how fast, and the rates decide the allocation. We measure them for the reference
judge by Gauss--Hermite quadrature, which evaluates both to machine precision out
to $m=3\times10^{7}$, beyond the reach of simulation.

The ceiling scales cleanly. The normalized quantity $\mu_M/\sqrt{2\log m}$ climbs
from $0.956$ at $m=2$ and settles at $c=1.254\pm0.002$ over the last eight
octaves, so $\mu_M(m)\approx c\sqrt{2\log m}$. Concretely $\mu_M$ rises from
$1.13$ at $m=2$ to $5.87$ at $m=65\,536$.

Selectivity scales less cleanly. A power law $q(m)^{-1}\propto m^{\theta}$ fits
$\log(1/q)$ against $\log m$ well in any window, but the local exponent drifts
downward, from $\theta=1.90$ fitting $m\ge16$ to $\theta=1.84$ fitting
$m\ge65\,536$. We quote $\theta=1.867$ from the $m\ge1024$ window. The exponent
exceeds $1$ in every window we fit, which is the qualitative fact that matters:
the ceiling is worth a logarithm in $m$ while reaching it costs a power of $m$.
Over the same range $q^{-1}$ grows from $8.7$ to $3.8\times10^{9}$.

\begin{figure}[h]
\centering
\begin{tikzpicture}
\begin{axis}[
  paperaxis, width=0.62\textwidth, height=5.4cm,
  tick label style={font=\small}, label style={font=\small},
  xlabel={judgments per candidate $m$}, ylabel={$\mathbb{E}[Q_{\hat\imath}]$ (sd)},
  xmin=-0.25, xmax=7.45, ymin=0.5, ymax=2.75,
  xtick={0,1,2,3,4,5,6}, xticklabels={$1$,$2$,$4$,$8$,$16$,$32$,$64$},
  ytick={1,1.5,2,2.5}, clip mode=individual,
]
\addplot[okgreen!55!black, line width=1.0pt, mark=*, mark size=1.3]
  coordinates {(0,0.729)(1,1.126)(2,1.565)(3,1.677)(4,1.558)(5,1.303)(6,0.961)};
\addplot[okorange, line width=1.0pt, mark=square*, mark size=1.3]
  coordinates {(0,0.723)(1,1.123)(2,1.589)(3,1.986)(4,2.021)(5,1.875)(6,1.642)};
\addplot[okvermillion, line width=1.0pt, mark=triangle*, mark size=1.6]
  coordinates {(0,0.724)(1,1.129)(2,1.592)(3,2.088)(4,2.352)(5,2.337)(6,2.160)};
\addplot[only marks, mark=o, mark size=3.2, okgrey!90, line width=0.7pt, forget plot]
  coordinates {(3,1.677)(4,2.021)(4,2.352)};
\node[font=\small, okvermillion,     anchor=west] at (axis cs:6.15,2.28) {$B{=}4096$};
\node[font=\small, okorange,         anchor=west] at (axis cs:6.15,1.70) {$B{=}1024$};
\node[font=\small, okgreen!55!black, anchor=west] at (axis cs:6.15,1.00) {$B{=}256$};
\end{axis}
\end{tikzpicture}
\caption{\textbf{The interior optimum the trade-off creates.} Expected selected
quality at three matched judge-call budgets, optimum circled, five-level judge.
The optimum is interior at every budget and does not decrease with the budget
($m^\star=8,16,16$), so neither best-of-$N$ ($m{=}1$) nor MBR ($m{=}\sqrt{B}$,
here $16,32,64$) sits on it.}
\label{fig:interior}
\end{figure}
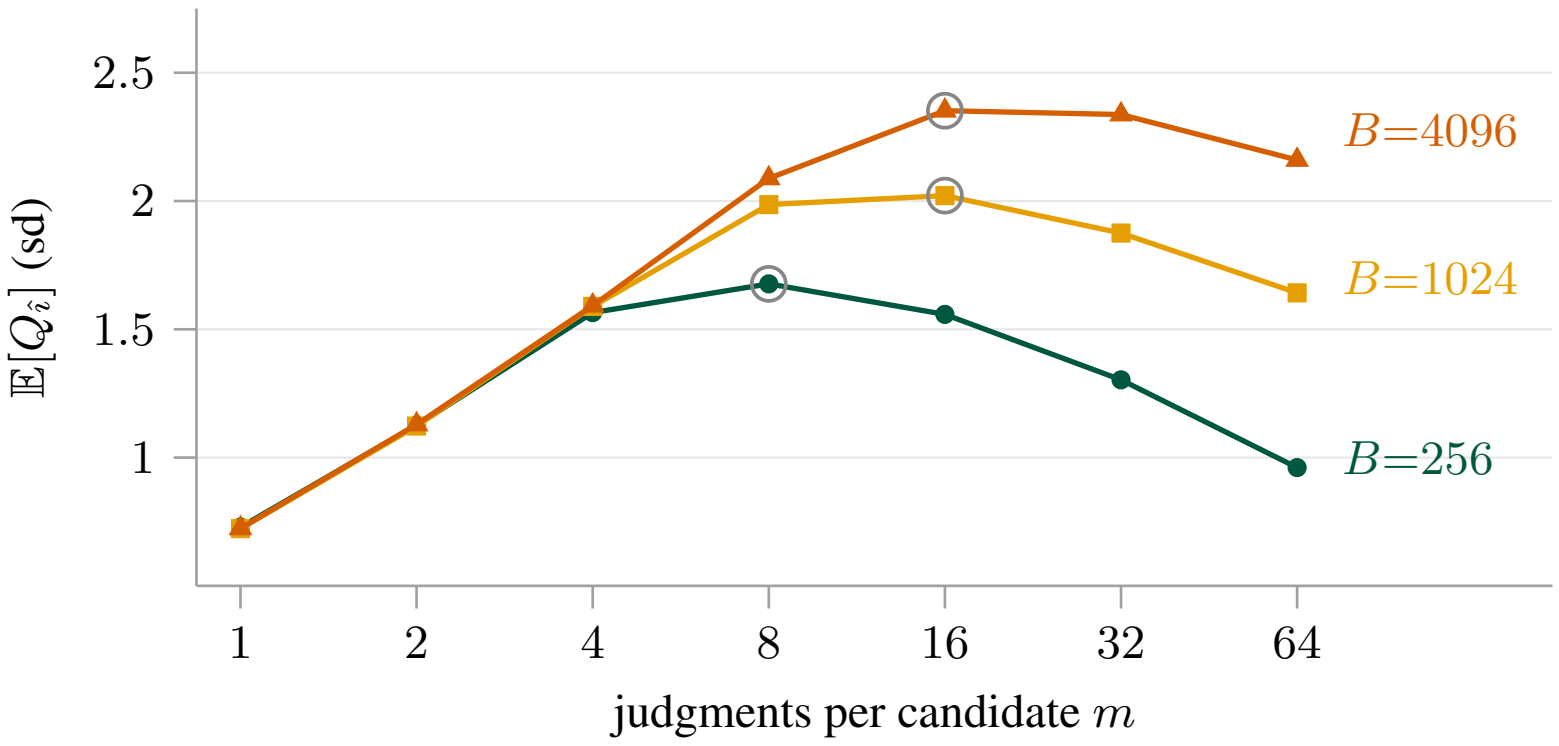

Locating the budget optimum from these two rates is tempting and we do not
attempt it in closed form. The natural argument squeezes
$\mathbb{E}[Q_{\hat\imath}]$ between $R(m)\mu_M(m)+(1-R(m))\min_j\mu_j$ and
$\mu_M(m)$ with $R(m)=1-(1-q)^{N}$, then treats the objective as
$\asymp R(m)\mu_M(m)$. That step is invalid precisely where it is needed. When
$Nq\ll1$ the two sides of the squeeze differ by a factor $1/R$, and the objective
is carried by the levels \emph{below} the top rather than by $R\mu_M$: at
$N=256$ and $Nq=0.086$ the true value is $1.33$ against $R\mu_M=0.18$, a factor
of $7.5$, and $9.4$ for a twenty-level grid. We therefore locate the optimum
numerically. Maximising the exact objective on a dyadic grid gives
$m^\star\propto B^{0.33}$ over $B\in[2^8,2^{26}]$, against MBR's $B^{0.5}$, and
at $m=\sqrt B$ the probability of reaching the purchased ceiling falls from
$0.046$ at $B=256$ to $0.0008$ at $B=10^6$.

\section{The continuous limit}\label{app:cont}


\begin{assumption}[Linear judge response]
\label{as:linear}
The population mean score of candidate $i$ is
\[
Z_i = \alpha Q_i + \beta T_i + c,
\]
where
\[
T_i = \mathbb{E}_{y' \sim p}[s(y_i,y')]
\]
is the typicality of $y_i$ under the model distribution as seen through the judge's agreement functional, and $c$ is constant across candidates. Each judge call returns
\[
Z_i + \varepsilon,
\qquad
\varepsilon \sim \mathcal{N}(0,\sigma^2),
\]
with judgment noise independent across calls and independent of $(Q_i,T_i)$. The pair $(Q_i,T_i)$ is jointly Gaussian with mean zero, $\sigma_Q=1$, $\sigma_T=\tau$, and correlation $\rho$.
\end{assumption}


\begin{theorem}[Accuracy times intensity]
\label{thm:cont}
Under Assumption 1, suppose $c^\star=\alpha+\beta\rho\tau>0$,
$v=\alpha^2+\beta^2\tau^2+2\alpha\beta\rho\tau>0$,
and $\sigma^2>0$. Define
\[
r(m)=\frac{c^\star}{\sqrt{v+\sigma^2/m}}.
\]
Then
\[
\mathbb{E}[Q_{\hat{\imath}}]=r(m)a_N,
\]
where $a_N=\mathbb{E}[\max_{i\leq N}\xi_i]$ for
i.i.d.\ standard normal $\xi_i$.

Under $B=Nm$ and the approximation
$a_N\simeq\sqrt{2\log N}$, the resulting continuous
objective has a unique interior maximizer on
$m\in(0,B/e)$, satisfying
\[
\log(B/m^\star)=1+\lambda m^\star,
\qquad \lambda=\frac{v}{\sigma^2}.
\]
For fixed model parameters and sufficiently large $B$,
$m^\star=\Theta(\log B)$.
\end{theorem}

This is the classical response-to-selection identity
\citep{falconer1996introduction} and is correct in its own regime. It is also
actively misleading for LLM judges, because $a_N$ is unbounded while the true
intensity is capped by Corollary~\ref{cor:ceiling}. The implied rule
under-allocates $m$, and Section~\ref{sec:sim} shows it performs worse than MBR on
ordinal judges.
This limitation motivates the discrete-score analysis developed in Theorem~\ref{thm:exact}.


\section{Recovery is free of \texorpdfstring{$N$}{N}}\label{app:recovery}

Under Theorem~\ref{thm:cont}, recovery, defined as the
fraction of the quality gap between random and oracle
selection closed by a selection rule, equals $r(m)$
and is independent of $N$. Since $r(m)$ increases
with $m$, maximizing recovery favors the largest
admissible number of judgments per candidate,
regardless of the corresponding reduction in
candidate pool size.

Recovery is therefore unsuitable for comparing
budget allocations in this setting. We instead
optimize absolute expected selected quality,
$\mathbb{E}[Q_{\hat\imath}]$, which accounts for
both judgment accuracy and candidate pool size.



\section{Selection Rules at Matched Budget}
\label{app:sota}

We compare seven selection procedures to examine the implications of the information limit established in Proposition~\ref{prop:info}. The comparison includes best-of-$N$, an MBR-inspired allocation, the best uniform allocation identified through oracle tuning, self-consistency, a knockout tournament, runoff selection, and selection with an additional continuous tie-breaking signal. The purpose is to distinguish improvements obtained by reallocating judgments within a fixed scoring scheme from those obtained through additional information.

All methods are evaluated using the reference five-level judge at budgets $B\in\{256,1024,4096\}$. Each condition uses 3,000 simulated prompts per seed and 20 random seeds. Table~\ref{tab:sota} reports mean selected quality and the observed minimum and maximum across seeds. These ranges describe variability across simulation runs and are not confidence intervals.

\begin{table*}[t]
\centering
\small
\caption{Selection quality under matched judge-call budgets using the reference five-level judge. Results are means and observed ranges across 20 seeds, with 3,000 simulated prompts per seed. The final column reports the average relative difference from the MBR-inspired baseline across the three budgets. The continuous tie-breaking baseline assumes access to an additional signal at no computational cost.}
\label{tab:sota}
\setlength{\tabcolsep}{5pt}
\begin{tabular}{@{}lcccc@{}}
\toprule
& \multicolumn{3}{c}{$\mathbb{E}[Q_{\hat\imath}]$ at budget $B$} & \\
\cmidrule(lr){2-4}
Selection rule & 256 & 1024 & 4096 & vs.\ MBR \\
\midrule

\multicolumn{5}{l}{\emph{Selection using the original discrete scores}} \\

Self-consistency\textsuperscript{\ddag}
& $0.000\,[-0.001,0.001]$
& $0.000\,[-0.001,0.000]$
& $0.000\,[-0.000,0.000]$
& $-100.0\%$ \\

Best-of-$N$ ($m=1$)\textsuperscript{\S}
& $0.728\,[0.704,0.756]$
& $0.724\,[0.691,0.751]$
& $0.718\,[0.679,0.761]$
& $-60.5\%$ \\

MBR ($m=\sqrt{B}$)
& $1.559\,[1.546,1.584]$
& $1.882\,[1.867,1.902]$
& $2.164\,[2.150,2.176]$
& --- \\

Best uniform $m$\textsuperscript{\dag}
& $\mathbf{1.681}\,[1.645,1.713]$
& $\mathbf{2.021}\,[1.997,2.037]$
& $\mathbf{2.347}\,[2.331,2.365]$
& $+7.9\%$ \\

\midrule
\multicolumn{5}{l}{\emph{Procedures using additional information}} \\

Knockout tournament\textsuperscript{\dag}
& $1.964\,[1.945,1.993]$
& $2.332\,[2.318,2.353]$
& $2.673\,[2.654,2.694]$
& $+24.5\%$ \\

Continuous tie-break\textsuperscript{$\parallel$}
& $2.084\,[2.065,2.100]$
& $2.377\,[2.350,2.400]$
& $2.630\,[2.603,2.646]$
& $+27.2\%$ \\

Runoff: screen then re-judge\textsuperscript{\dag\P}
& $1.826\,[1.806,1.854]$
& $2.148\,[2.120,2.170]$
& $2.427\,[2.409,2.445]$
& $+14.5\%$ \\

\bottomrule
\end{tabular}

\vspace{2mm}
\begin{minipage}{0.98\textwidth}
\footnotesize
\textsuperscript{\dag}
Hyperparameters are oracle-tuned. These results characterize the evaluated method families rather than directly deployable procedures.

\textsuperscript{\S}
Best-of-$N$ uses the default scoring grid. Its performance after threshold optimization is reported in Section~\ref{sec:sim}.

\textsuperscript{\P}
Runoff uses $B/2$ calls for initial screening and at most $B/2$ calls for re-evaluation, keeping its total judging cost within $B$.

\textsuperscript{\ddag}
Self-consistency requires a discrete answer representation that is not naturally defined in this simulator. We construct five answer classes through an equal-width discretization of latent quality. Its results depend on this modeling choice.

\textsuperscript{$\parallel$}
The continuous tie-breaking baseline assumes a zero-cost additional signal correlated with quality. It illustrates the potential value of resolving highest-score ties rather than representing a directly deployable method under identical resource assumptions.
\end{minipage}
\end{table*}

\paragraph{Uniform allocation.}
The best uniform allocation improves upon the MBR-inspired allocation across all three budgets, with an average relative improvement of $7.9\%$. At $B=256$, expected selected quality increases from $1.559$ to $1.681$, while at $B=4096$ it increases from $2.164$ to $2.347$. These results are consistent with the allocation analysis in Section~\ref{sec:allocation}: repeated judgments can improve discrimination, but their cost reduces the number of candidates available for selection.

The default best-of-$N$ configuration performs substantially worse than the MBR-inspired allocation in this comparison. However, the default-grid result combines the effects of allocation and rubric design. As shown in Section~\ref{sec:sim}, optimizing the highest-score threshold considerably improves best-of-$N$ performance. Comparisons between allocation strategies should therefore account for the scoring configurations assigned to them.

\paragraph{Selection using additional information.}
The knockout tournament, continuous tie-breaking baseline, and budget-matched runoff achieve higher expected quality than the evaluated uniform allocations in this simulation. Unlike uniform repeated judging, these procedures obtain information through pairwise comparisons, an additional continuous signal, or targeted re-evaluation after an initial screening stage.

Their results require different interpretations. The knockout tournament is simulated using noisy pairwise comparisons based on underlying candidate quality. Its reported configuration therefore represents performance under this comparison model, not a direct measurement of an existing deployed judge. The continuous tie-breaking baseline assumes that an additional signal correlated with candidate quality is available without computational cost. This assumption isolates the potential value of resolving highest-score ties, but would generally require an additional mechanism in practice.

Runoff provides a comparison under an explicitly matched judge-call budget. It allocates half of its budget to screening and the remainder to additional judgments of promoted candidates. 

Under the budget-matched protocol, runoff achieves expected selected qualities of $1.826$, $2.148$, and $2.427$ at budgets of $256$, $1024$, and $4096$, respectively. Relative to the MBR-inspired allocation, these correspond to improvements of approximately $17.1\%$, $14.1\%$, and $12.2\%$. The average relative improvement is $14.5\%$. Thus, runoff retains an advantage under the simulated conditions after its additional evaluation cost is accounted for, although its relative improvement decreases as the budget increases.

\paragraph{Interpretation.}
The comparison illustrates the distinction between reallocating judgments within a fixed discrete scoring scheme and obtaining additional information about candidates. The information bound of Proposition~\ref{prop:info} applies to selection based on a fixed collection of observed discrete scores. Changing the evaluation procedure or introducing an additional signal changes the information available to selection and can therefore change the achievable performance.

The experiment does not establish a general ordering among the evaluated procedures. Their information requirements differ, some configurations use oracle-tuned parameters, and the simulated pairwise comparison and continuous tie-breaking mechanisms are not necessarily available in deployment. The central implication is that improved allocation within an existing scoring scheme and improved access to candidate information are distinct approaches to overcoming the limitations of discrete-score selection.

\section{Setting the design without labels}\label{app:psi}

Corollary~\ref{cor:kfree} makes the design problem one-dimensional and, more
usefully, makes its controlling quantity \emph{observable}. The selectivity
$q=\mathbb{P}(\bar S=s_M)$ is the empirical rate at which candidates attain the
top score level. It requires no ground truth: count them.

\paragraph{Procedure.} On a few dozen calibration prompts, draw $N$ candidates
and issue the design's $m$ judge calls each. Record the empirical survival
profile $\hat S_j=\widehat{\mathbb{P}}(\bar S\ge s_j)$, identify the highest
\emph{reached} level $j^\star=\max\{j:N\hat S_j\ge1\}$, and report $\hat
S_{j^\star}$. Among admissible designs, prefer the one making $\hat S_{j^\star}$
smallest, breaking ties toward more levels.

Targeting the \emph{nominal} top level instead systematically avoids the designs
the oracle prefers, because good designs operate on a level below their top,
which is what Corollary~\ref{cor:kfree} says. Read $N\hat S_{j^\star}$ as a regime diagnostic. Much greater than $1$ and the
bar is being cleared by many candidates, so ties dominate, extra levels below it
are idle, and the bar should be raised. Close to $1$ and roughly one candidate
clears it. Much less than $1$ at every level and the budget cannot resolve this
pool at all, which is a result worth reporting rather than a design to deploy.

The rule uses no labels at any point, and $\hat q$ is a binomial proportion, so
its standard error is available in closed form. What it does \emph{not} do is
tell you whether the top level is well correlated with quality; that is
$\mu_M$, which is not observable without labels, and the design rule above is
agnostic to it. That is the honest limit of a label-free procedure here.

\paragraph{Calibration cost.}
Independently evaluating all 210 designs on 64 calibration prompts requires approximately $3.4\times10^6$ judge calls, equivalent to about 13,400 deployment prompts at $B=256$. Reusing candidate pools and judgments across designs could reduce this cost, but the savings have not been measured. The reported experiment searches 210 designs with $m\in\{1,2,4,8,16\}$; including $m=32$ changes both the search space and the resulting calibration estimates.

\section{Distribution-free checks}\label{app:distfree}

Theorem~\ref{thm:exact} assumes nothing about $Q$ or the judge's response
function. We tested the formula against Monte Carlo at $m=4$, $N=256$, and tested
saturation by comparing the gain from $N=64$ to $N=1024$ against the gain from
$N=16{,}384$ to $N=262{,}144$.

\begin{center}
\small
\captionof{table}{\textbf{Distribution-free checks} at $m=4$, $N=256$. Neither the
exact formula nor saturation fails when the quality distribution and the judge's
response function are changed. Early gain is
$\mathbb{E}[Q]_{1024}-\mathbb{E}[Q]_{64}$; late gain is
$\mathbb{E}[Q]_{262144}-\mathbb{E}[Q]_{16384}$.}
\label{tab:distfree}
\setlength{\tabcolsep}{11pt}
\renewcommand{\arraystretch}{1.1}
\begin{tabular}{@{}l S[table-format=1.3] S[table-format=1.3] S[table-format=1.3] S[table-format=1.3]@{}}
\toprule
& \multicolumn{2}{c}{$\mathbb{E}[Q_{\hat\imath}]$} & \multicolumn{2}{c}{scaling in $N$}\\
\cmidrule(lr){2-3}\cmidrule(l){4-5}
{setting} & {Eq.~\eqref{eq:exact}} & {Monte Carlo} & {early gain} & {late gain}\\
\midrule
\multicolumn{5}{@{}l}{\emph{quality distribution changed}}\\
lognormal & 3.007 & 2.999 & 0.055 & 0.000\\
bimodal & 1.368 & 1.360 & 0.020 & 0.000\\
heavy-tailed $t_3$ & 2.117 & 2.081 & 0.151 & 0.000\\
\addlinespace[2pt]
\multicolumn{5}{@{}l}{\emph{judge response function changed}}\\
saturating ($\tanh$) & 1.208 & 1.215 & 0.024 & 0.000\\
non-monotone (quadratic) & 1.009 & 1.000 & 0.050 & 0.000\\
\bottomrule
\end{tabular}
\end{center}

\subsection{Additional Robustness Experiments}
\label{app:robustness}



We compared two-level and twenty-level grids sharing the highest-score threshold under heteroskedastic judgment noise and non-monotone conditional quality. For the heteroskedastic condition, judgments are generated as $Z+\sigma(Z)\varepsilon$, where $\varepsilon\sim\mathcal N(0,1)$ and $\sigma(Z)=\sigma\,(1+0.5\tanh(Z/2))$. Thus, the noise scale varies smoothly with the population score, from approximately $0.5\sigma$ to $1.5\sigma$. When the top score is frequently reached, both grids agree to numerical precision in these tests. Suppressing some intermediate score levels produces approximate rather than exact agreement, with a remaining spread of $0.049$ at $Nq\approx24$. These are constructed violations of the reference threshold model, not guarantees for arbitrary judge behavior.

We also introduced a shared per-prompt component yielding candidate correlations of $\rho_{\mathrm{cand}}\in\{0,0.3,0.6\}$. Above the selectivity transition, the difference between the two grids is below $0.004$ at every tested correlation. Below it, their differences are $1.26$, $0.98$, and $0.62$, respectively. Correlation has a larger effect on predicted quality: at correlations $0.3$ and $0.6$, the two-level rubric attains $0.554$ and $0.347$, respectively, compared with the independent-candidate value of $0.725$. The corresponding reductions are approximately $24\%$ and $52\%$. Although these reductions resemble the direction of the real-judge prediction gap, these experiments do not establish that correlation explains it.

\section{Two-resource accounting}\label{app:twocost}

Let $c_g$ be the cost of generating a candidate and $c_j$ that of a judge call, so
$B=c_gN+c_jNm$ and $N(m)=B/(c_g+c_jm)$. Substituting into \eqref{eq:alloc} leaves
the structure intact: $\mu_M(m)$ and $q(m)$ are properties of the judge and are
unchanged, and only the pool size available at each $m$ shrinks.

The shift is toward \emph{larger} $m$, not smaller: the ratio of the two-resource
pool to the judge-only pool is $c_jm/(c_g+c_jm)$, increasing in $m$, so
generation cost penalises small $m$ proportionally more. It is too small to
resolve on a dyadic grid.

\section{Pseudocode}\label{app:algo}

\begin{center}
\small
\begin{minipage}{0.86\textwidth}
\hrule\vspace{3pt}
\textbf{Selectivity-targeted design} (label-free)\\[2pt]
\hrule\vspace{4pt}
\textbf{Input:} judge $J$, generator $p$, budget $B$ judge calls per prompt,
calibration prompts $X_{\mathrm{cal}}$, admissible designs
$\mathcal{D}=\{(\text{grid},m):N=\lfloor B/m\rfloor\ge2\}$.\\
\textbf{Calibration (once, no labels):}\\
\hspace*{1em}1. \textbf{for} each design $d\in\mathcal{D}$:\\
\hspace*{2em}a. For each $x\in X_{\mathrm{cal}}$: sample $N$ candidates, issue
$m$ calls each under $d$'s grid.\\
\hspace*{2em}b. Form the survival profile $\hat S_j$ of the $m$-call scores;
set $j^\star_d=\max\{j:N\hat S_j\ge1\}$ and record $\hat S_{j^\star}(d)$.\\
\hspace*{1em}2. $d^\star\leftarrow\arg\min_d \hat S_{j^\star}(d)$, breaking ties
toward more levels.\\
\hspace*{1em}3. \emph{Diagnostics:} report $N\hat S_{j^\star}(d^\star)$, the
realised atom masses, and the tie rate at the top. If no level of any design
satisfies $N\hat S_j\ge1$, report that the budget cannot resolve this pool and
stop.\\
\textbf{Deployment (per prompt):}\\
\hspace*{1em}4. Sample $N=\lfloor B/m^\star\rfloor$ candidates, issue $m^\star$
calls each, return the argmax of the candidate means with uniform tie-breaking.\\
\vspace{2pt}\hrule
\end{minipage}
\end{center}

Step 2 breaks ties toward more levels because of
Corollary~\ref{cor:kfree}: extra levels cost nothing when the bar is cleared and
protect the design when it is not.


\section{LLM-Judge Experiments: Additional Results and Analysis}
\label{app:llm}

\begin{figure}[h]
\centering
\includegraphics[width=0.86\textwidth]{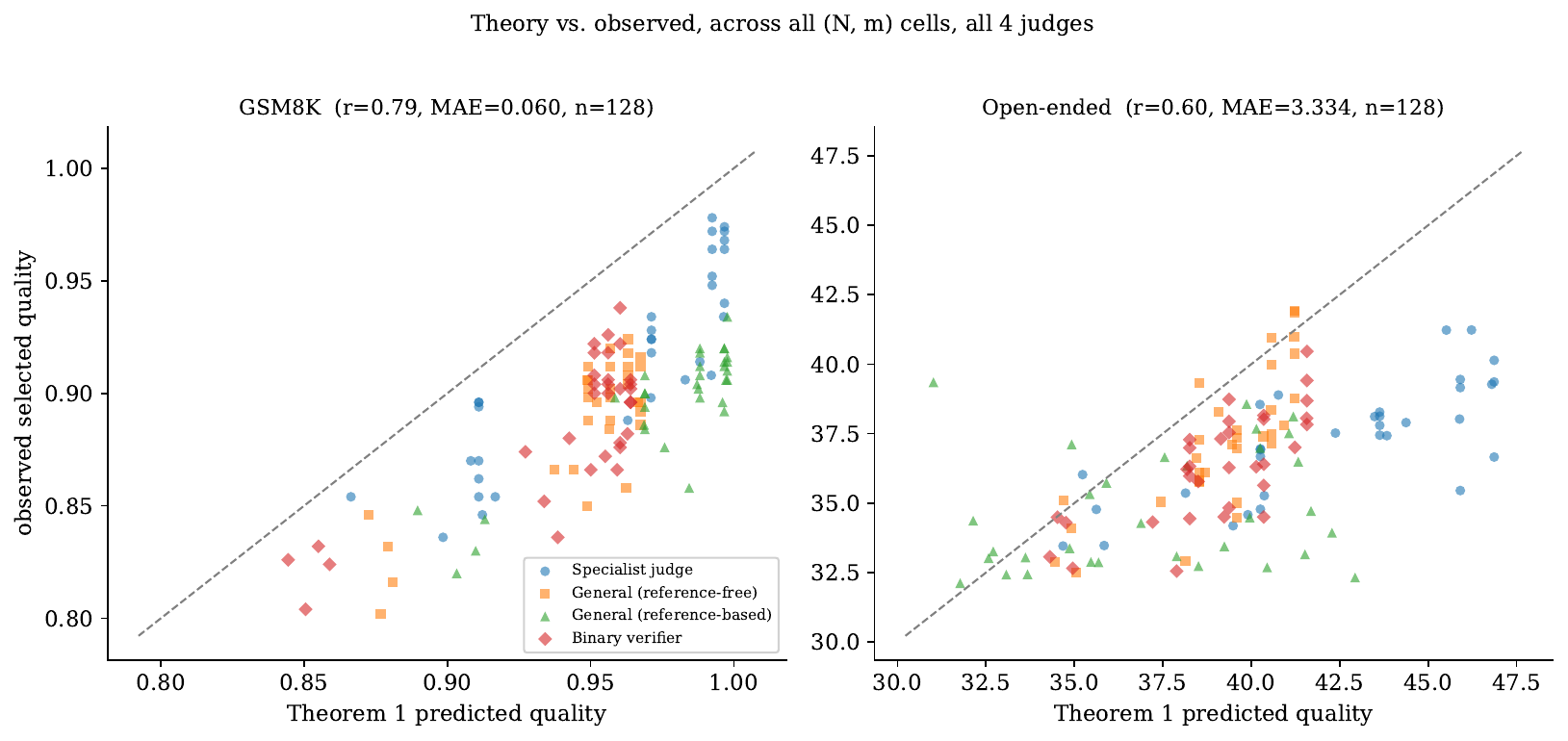}
\caption{Predicted and observed selected-answer quality across the evaluated combinations of candidate pool size and repeated judgments, using four judges and both tasks. Each task contributes 128 experimental cells drawn from four shared candidate pools. The dashed line indicates perfect agreement. The systematic discrepancy illustrates the limitations of applying the independent-candidate model directly to the observed evaluation data.}
\label{fig:scatter}
\end{figure}

\begin{figure}[h]
\centering
\includegraphics[width=0.86\textwidth]{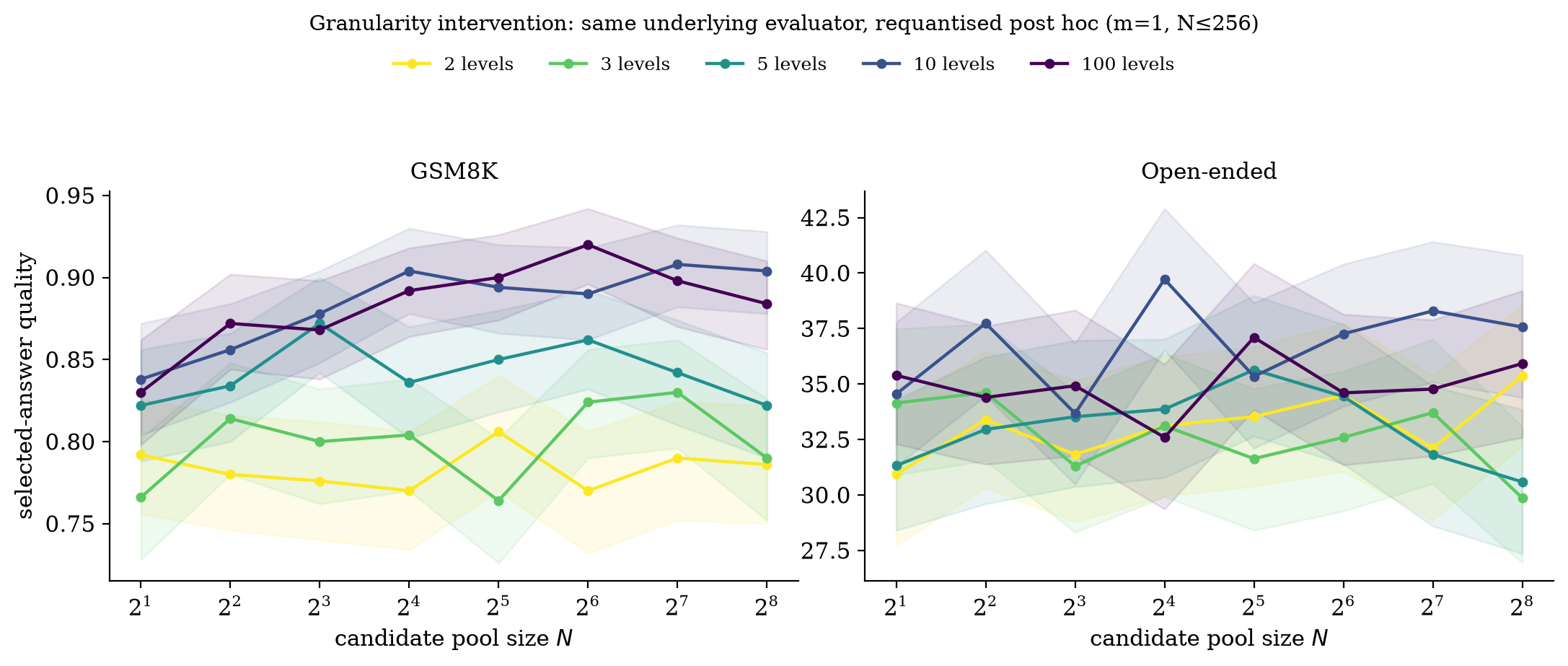}
\caption{Controlled granularity intervention. Selected-answer quality against candidate pool size for an evaluator whose outputs are requantised to $2$, $3$, $5$, $10$, and $100$ levels at $m=1$. The generator, prompts, candidate pools, and underlying evaluator are held fixed. The GSM8K curves separate according to score resolution, whereas the open-ended curves show substantially less separation.}
\label{fig:granularity}
\end{figure}

\begin{figure}[h]
\centering
\includegraphics[width=0.86\textwidth]{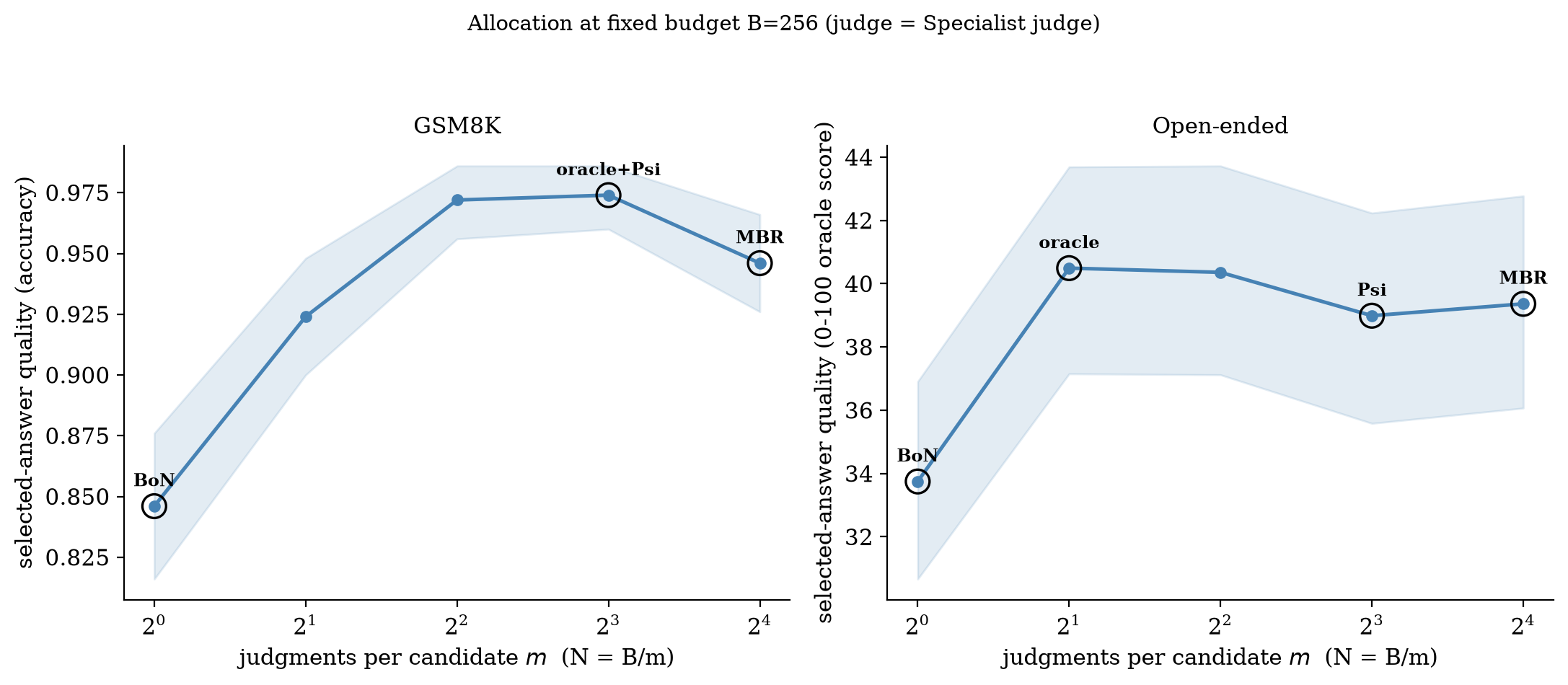}
\caption{Selected-answer quality under a fixed judging budget of $B=256$, varying the number of judgments per candidate with $N=B/m$, using the specialist judge. Circled points identify best-of-$N$ ($m=1$), the MBR-inspired allocation ($m=16$), the best observed allocation in the sweep, and the allocation selected by the label-free procedure of Appendix~\ref{app:psi}. On GSM8K, the peak interval excludes the best-of-$N$ interval and overlaps the MBR interval.}
\label{fig:allocation}
\end{figure}

This appendix provides the additional results supporting Section~\ref{sec:llmexp}. Figure~\ref{fig:saturation} presents the selection curves for the reference-free judge, and Figure~\ref{fig:scatter} compares theoretical predictions with observed quality across the evaluated judges and tasks. Figure~\ref{fig:granularity} and Table~\ref{tab:granularity} report the controlled score-granularity intervention, while Table~\ref{tab:e6wild} summarises the score distributions and observed saturation behavior of the original judges. Figure~\ref{fig:allocation} shows selection quality under a fixed judging budget. We then examine the rubric-strictness experiment in greater detail, using prompt-specific score distributions to investigate the discrepancy between aggregate selectivity and observed selection quality.

\subsection{Selection Saturation and Model Predictions}

\begin{figure}[h]
\centering
\includegraphics[width=0.86\textwidth]{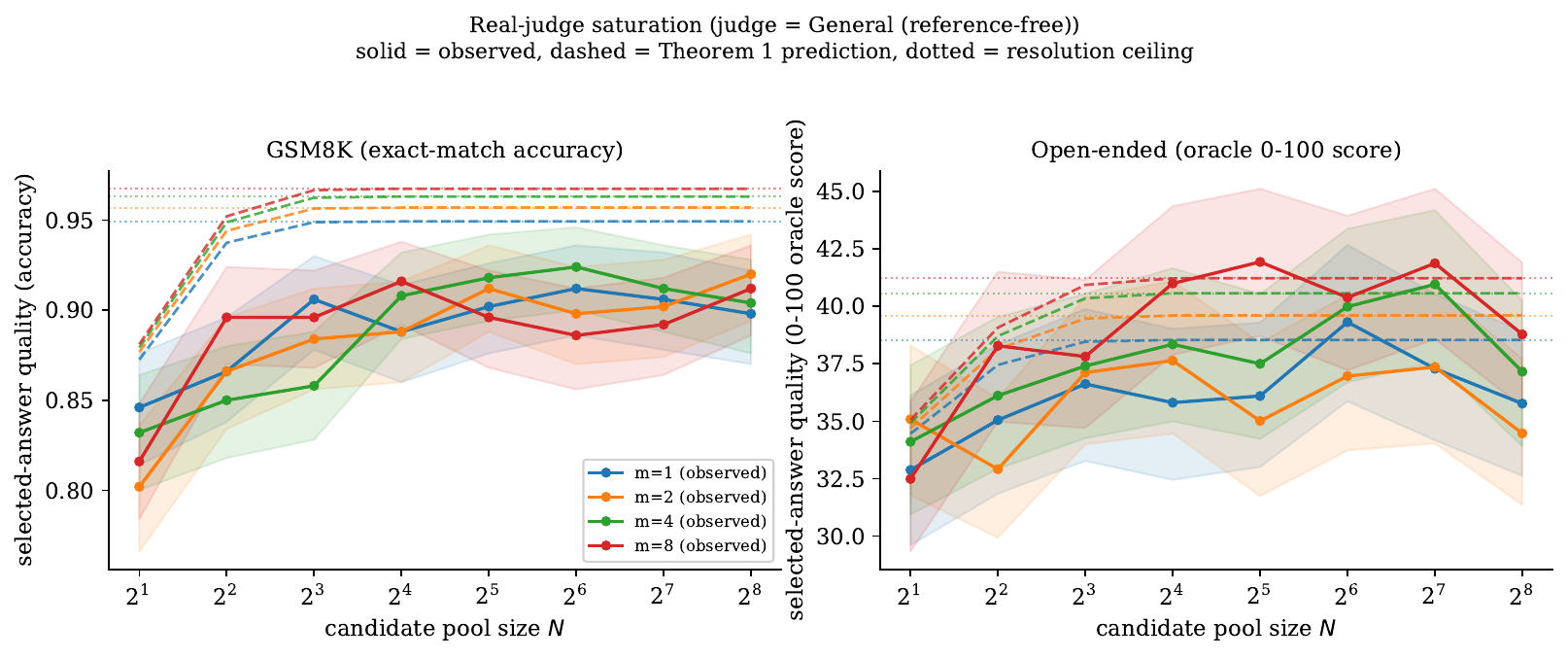}
\caption{Real-judge saturation. Selected-answer quality against candidate pool size $N$ for the general-purpose reference-free judge on both tasks. Solid lines show observed quality with bootstrap $95\%$ intervals; dashed lines show the prediction from Theorem~\ref{thm:exact} using empirically estimated score probabilities and conditional qualities at each $m$; dotted lines show the corresponding highest-score ceilings $\mu_M$. The intervals do not separate the different $m$ curves on either task.}
\label{fig:saturation}
\end{figure}

Figure~\ref{fig:saturation} shows diminishing returns as the candidate pool increases, broadly consistent with the existence of a selection ceiling. However, the quantitative predictions do not fully explain the observed results. On GSM8K, the approximately $0.06$ discrepancy between predicted and observed quality is substantial relative to the total observed improvement. Candidate dependence and variation across prompts may contribute to this difference, but saturation alone cannot identify its cause.

\subsection{Controlled Score Granularity}

\begin{table*}[t]
\centering
\caption{Highest-score ceiling $\mu_M$, selectivity $q$, and the smallest reported candidate pool size within $2\%$ of the ceiling under controlled requantization. The open-ended $100$-level saturation point is extrapolated beyond the evaluated range of $N\leq256$. The GSM8K $100$-level configuration has $q=0.515$ and should not be interpreted as unrestricted continuous scoring. Quality is measured using task accuracy for GSM8K and the $0$--$100$ oracle scale for the open-ended task.}
\label{tab:granularity}
\small
\begin{tabular}{@{}lccccc@{}}
\toprule
Task & Levels & Ceiling $\mu_M$ & $q$ & Saturation $N$ & $Nq$ \\
\midrule
GSM8K       & 2   & 0.778 & 0.923 & 2    & 1.85 \\
GSM8K       & 3   & 0.820 & 0.856 & 2    & 1.71 \\
GSM8K       & 5   & 0.881 & 0.737 & 4    & 2.95 \\
GSM8K       & 10  & 0.951 & 0.543 & 4    & 2.17 \\
GSM8K       & 100 & 0.957 & 0.515 & 4    & 2.06 \\
\addlinespace
Open-ended  & 2   & 31.07 & 0.930 & 2       & 1.86 \\
Open-ended  & 3   & 31.29 & 0.906 & 2       & 1.81 \\
Open-ended  & 5   & 31.75 & 0.844 & 2       & 1.69 \\
Open-ended  & 10  & 39.37 & 0.287 & 16      & 4.59 \\
Open-ended  & 100 & 40.61 & 0.003 & $1024^*$ & 3.07 \\
\bottomrule
\end{tabular}

\vspace{2mm}
\begin{minipage}{0.92\textwidth}
\footnotesize
$^*$ Extrapolated saturation point. No candidate pool larger than $N=256$ was evaluated.
\end{minipage}
\end{table*}

Table~\ref{tab:granularity} shows that increasing scoring resolution can substantially change both the highest-score ceiling and the probability of reaching it. The reported $Nq$ values provide a useful description of the observed transition, but should not be interpreted as evidence of a universal saturation threshold. In particular, one entry is extrapolated rather than observed, and the estimated ceiling depends on the evaluated scoring distribution.

\subsection{Original Judge Configurations}

\begin{table*}[t]
\centering
\caption{Naturally realised score resolution and saturation for each judge, without requantization. Predicted saturation is calculated from the estimated top-score frequency. Observed saturation is the smallest evaluated $N$ whose bootstrap interval contains the estimated ceiling. A dash indicates that no evaluated pool size meets this criterion. These observed crossings are descriptive and do not constitute formal tests of the theoretical saturation boundary.}
\label{tab:e6wild}
\small
\begin{tabular}{@{}llccccc@{}}
\toprule
Task & Judge & Levels & $q$ & Predicted $N$ & Observed $N$ & $Nq$ \\
\midrule
GSM8K & specialist          & 5 & 0.649 & 4   & 32  & 20.77 \\
GSM8K & general, ref-free   & 5 & 0.550 & 4   & --- & --- \\
GSM8K & general, ref-based  & 5 & 0.577 & 4   & --- & --- \\
GSM8K & binary verifier     & 2 & 0.526 & 8   & --- & --- \\
\addlinespace
Open-ended & specialist         & 5 & 0.341 & 8   & 16  & 5.46 \\
Open-ended & general, ref-free  & 5 & 0.483 & 8   & 8   & 3.86 \\
Open-ended & general, ref-based & 5 & 0.033 & 128 & 128 & 4.22 \\
Open-ended & binary verifier    & 2 & 0.485 & 8   & 8   & 3.88 \\
\bottomrule
\end{tabular}
\end{table*}

For the four open-ended judges, the products of estimated top-score frequency and observed saturation pool size range from $3.86$ to $5.46$, despite substantial variation in $q$. This pattern is consistent with the theoretical motivation for examining $Nq$, although the sample is small and the saturation criterion is based on interval overlap rather than a formal crossing test. The GSM8K results show less agreement with the corresponding predictions.

These comparisons also use aggregate score frequencies. As the prompt-specific analysis below demonstrates, an aggregate frequency may conceal considerable variation in the probability of reaching the highest score for individual prompts.

\subsection{Judgment Allocation}

The budget sweep illustrates the interaction between repeated evaluation and candidate pool size on real-judge data. Its results should be distinguished from the oracle-tuned simulation comparisons in Section~\ref{sec:sim}, which separately optimize rubric design.

\subsection{Rubric Formulations}
\label{app:rubrics}

The three formulations used in Section~\ref{sec:llmexp} share one system
prompt and differ only in a single added sentence. The shared text is:

\begin{quote}\small
``You are grading a response on a 1-5 rubric: 1=very poor, 2=poor,
3=acceptable, 4=good, 5=excellent. [\emph{formulation-specific sentence}]
Respond with ONLY the integer 1-5.''
\end{quote}

\begin{table}[h]
\centering
\small
\caption{Formulation-specific sentence inserted in the shared system
prompt. All other text, the user message, the judge, and the cached
candidates are identical across formulations.}
\label{tab:rubric_text}
\begin{tabular}{@{}lp{0.72\linewidth}@{}}
\toprule
Formulation & Inserted sentence \\
\midrule
Lenient & ``Be generous: award a 5 to any response that is clearly good,
even if not flawless.'' \\
Moderate & (none) \\
Strict & ``Reserve a 5 for a response that is truly exceptional and
essentially flawless; almost every response should score 4 or below.'' \\
\bottomrule
\end{tabular}
\end{table}

The user message is ``Task:\textbackslash n\{task\}\textbackslash n\textbackslash
nResponse to grade:\textbackslash n\{response\}''. No reference answer is
supplied, so all three formulations are reference-free. Each candidate
receives one judge call per formulation ($m=1$) from the general
instruction-tuned judge (\texttt{openai/gpt-4o-mini}) at temperature $0.7$ with a maximum of $200$ output tokens. The score is the
first digit in $\{1,\dots,5\}$ found in the output; outputs containing no such
digit are assigned the middle score 3. Such outputs are not logged
separately in the cache, so their frequency is not reported.

\subsection{Prompt-Specific Analysis of Rubric Strictness}
\label{app:prompt_selectivity}

The rubric-strictness experiment in Section~\ref{sec:llmexp} evaluates three formulations of the same five-level rubric. The lenient formulation awards the highest score generously, the moderate formulation uses the original rubric wording, and the strict formulation reserves the highest score for exceptional responses. The judge, prompts, candidate pools, and independent quality measurements are held fixed. Each formulation is evaluated on 20 prompts with 256 cached candidates per prompt.

The experimental procedure samples candidates without replacement from each cached pool. For every trial, it selects the candidate with the highest observed rubric score, breaking ties uniformly, and records that candidate's independently measured quality. The reported curves average selected quality across trials.

\paragraph{Aggregate and prompt-specific selectivity.}
The analysis first calculates the highest-score frequency by pooling judgments across all evaluated prompts. This produces frequencies of $\hat q = 0.768$, $0.497$, and $0.111$ for the lenient, moderate, and strict formulations, respectively. Throughout this section, $s_M$ denotes the highest level of the five-point rubric. It is realized as the empirical maximum score within every prompt-formulation combination examined here, so the pooled and per-prompt frequencies below refer to the same level.

To examine variation between prompts, we instead estimate
\begin{equation}
\hat q_p
=
\frac{1}{M_p}
\sum_{i=1}^{M_p}
\mathbb{I}\!\left[S_{p,i}=s_M\right],
\label{eq:prompt_q}
\end{equation}
where $M_p=256$ is the number of cached candidates for prompt $p$ and $S_{p,i}$ is the rubric score of candidate $i$ under prompt $p$.

Table~\ref{tab:prompt_q_summary} summarises the resulting distributions. The lenient and moderate formulations are comparatively homogeneous: all but one prompt under the moderate formulation have $\hat q_p \ge 1/16$, and none has $\hat q_p < 1/64$. The strict formulation is substantially more heterogeneous. Its median top-score frequency is $0.057$, roughly half its pooled frequency of $0.111$. Ten of the 20 prompts have frequencies below $1/16$, five have frequencies below $1/64$, and one prompt never receives the highest score among its 256 cached candidates.

\begin{table}[h]
\centering
\caption{Pooled and prompt-specific top-score frequencies for the three rubric formulations, calculated from 20 prompts with 256 cached candidates each. Threshold counts refer to the number of prompts meeting each condition.}
\label{tab:prompt_q_summary}
\small
\begin{tabular}{@{}lccc@{}}
\toprule
Statistic & Lenient & Moderate & Strict \\
\midrule
Pooled $\hat q$ & 0.768 & 0.497 & 0.111 \\
Median $\hat q_p$ & 0.799 & 0.490 & 0.057 \\
Prompts with $\hat q_p<1/16$ & 0 & 1 & 10 \\
Prompts with $\hat q_p<1/64$ & 0 & 0 & 5 \\
Prompts with $\hat q_p=0$ & 0 & 0 & 1 \\
\bottomrule
\end{tabular}
\end{table}

The discrepancy between the pooled and prompt-specific frequencies matters directly for interpreting saturation under Corollary~\ref{cor:kfree}: the probability of reaching the top rubric level depends on both $N$ and $q$, and $q$ varies substantially across prompts. The pooled strict-rubric frequency, considered alone, suggests that the highest score should be reached frequently at $N=256$. However, this aggregate value masks prompts for which the top score is considerably rarer or never observed. For such prompts, increasing the candidate pool can remain beneficial even when the pooled statistic suggests that selection is approaching saturation. A single pooled $\hat q$ is therefore an incomplete diagnostic for heterogeneous prompt populations; the distribution of prompt-specific $\hat q_p$ values provides a more informative characterization.
\paragraph{Exact finite-pool calculation.}
We investigate this explanation using the observed scores and independent quality measurements of the cached candidates. Rather than treating the pooled observations as a single population, we calculate expected selection quality separately for each prompt.

For prompt $p$, let $s_0<\cdots<s_M$ denote the distinct observed score levels and let $n_{pj}$ be the number of cached candidates receiving score $s_j$. Define
\[
C_{pj}=\sum_{k=0}^{j}n_{pk},
\qquad
C_{p,-1}=0,
\]
and let $\hat\mu_{pj}$ be the mean measured quality of candidates receiving score $s_j$.

Because the experiment samples without replacement from $M_p$ cached candidates, the probability that the highest score in a sample of size $N$ is $s_j$ is
\begin{equation}
P_{pj}(N)
=
\frac{\binom{C_{pj}}{N}
-
\binom{C_{p,j-1}}{N}}
{\binom{M_p}{N}},
\label{eq:finite_pool_probability}
\end{equation}
with $\binom{a}{N}=0$ when $a<N$.

Uniform tie-breaking implies that the conditional expected quality of the selected candidate, given that the highest observed score is $s_j$, equals $\hat\mu_{pj}$. Expected selected quality for prompt $p$ is therefore
\begin{equation}
\hat G_p(N)
=
\sum_{j=0}^{M}
P_{pj}(N)\hat\mu_{pj}.
\label{eq:finite_pool_selection}
\end{equation}

Finally, we average the prompt-specific expectations:
\begin{equation}
\hat G_{\mathrm{prompt}}(N)
=
\frac{1}{P}
\sum_{p=1}^{P}\hat G_p(N),
\label{eq:prompt_average_prediction}
\end{equation}
where $P=20$ is the number of evaluated prompts.

This calculation is exact conditional on the observed finite candidate pools, their cached rubric scores, and their measured qualities. It does not estimate uncertainty over newly generated candidates or unseen prompts, and it is not an independent validation of the quality measurements themselves.

\paragraph{Predicted and observed selection quality.}
Table~\ref{tab:prompt_predictions} compares the prompt-specific finite-pool predictions with the means reported by the original experiment. The predictions reproduce the principal qualitative behavior of the observed curves. Under lenient scoring, expected quality approaches its finite-pool plateau quickly. Moderate scoring produces a smaller but more gradual improvement, while strict scoring continues to benefit substantially from larger candidate pools.

\begin{table*}[t]
\centering
\caption{Observed selected quality and exact prompt-specific finite-pool predictions for the rubric-strictness experiment. Predictions are computed from the cached candidate scores and quality measurements, then averaged equally across the 20 prompts.}
\label{tab:prompt_predictions}
\small
\begin{tabular}{@{}rcccccc@{}}
\toprule
& \multicolumn{2}{c}{Lenient}
& \multicolumn{2}{c}{Moderate}
& \multicolumn{2}{c}{Strict} \\
\cmidrule(lr){2-3}
\cmidrule(lr){4-5}
\cmidrule(l){6-7}
$N$
& Observed & Predicted
& Observed & Predicted
& Observed & Predicted \\
\midrule
2   & 26.81 & 27.27 & 27.44 & 27.96 & 27.33 & 27.75 \\
4   & 28.18 & 27.47 & 29.60 & 29.04 & 28.08 & 29.16 \\
8   & 27.01 & 27.50 & 28.52 & 29.56 & 31.80 & 30.90 \\
16  & 26.93 & 27.51 & 29.44 & 29.75 & 32.77 & 32.83 \\
32  & 29.25 & 27.51 & 29.96 & 29.86 & 34.37 & 34.61 \\
64  & 27.08 & 27.51 & 30.79 & 29.92 & 33.57 & 36.09 \\
128 & 28.34 & 27.51 & 30.62 & 29.93 & 36.55 & 37.34 \\
256 & 27.51 & 27.51 & 28.16 & 29.93 & 40.75 & 38.56 \\
\bottomrule
\end{tabular}
\end{table*}

Between $N=2$ and $N=256$, the finite-pool calculation predicts improvements of $0.24$, $1.97$, and $10.82$ quality points for the lenient, moderate, and strict formulations, respectively. The corresponding observed improvements are $0.70$, $0.72$, and $13.42$ points.

The prompt-specific predictions therefore reproduce the ordering and the substantial difference in improvement between strict and lenient scoring. They also account for the continued increase under strict scoring more effectively than an interpretation based solely on pooled top-score frequency. Differences remain between predicted and observed values, particularly at larger pool sizes under strict scoring. The present calculation identifies prompt heterogeneity as an important explanation of the qualitative behavior, but does not establish that it accounts for every quantitative difference.

\paragraph{Uncertainty across prompts.}
We further assess the variability of the predicted improvements by resampling the 20 prompts with replacement, using 20,000 bootstrap replicates. The estimated improvements from $N=2$ to $N=256$ are $0.24$ for the lenient rubric, $1.97$ for the moderate rubric, and $10.82$ for the strict rubric, with corresponding percentile bootstrap intervals of $[0.07,0.45]$, $[0.96,3.08]$, and $[4.93,17.74]$. Using paired prompt resampling, the strict rubric's improvement exceeds the lenient rubric's by $10.58$ points, with an interval of $[4.76,17.35]$, and the moderate rubric's by $8.85$ points, with an interval of $[3.36,15.08]$. These intervals describe variation across the evaluated prompts, conditional on their cached candidates, judgments, and quality measurements.

\paragraph{Interpretation and limitations.}
The results illustrate a distinction between the pooled score distribution and prompt-conditioned selection behavior. When candidate pools belong to different prompts, averaging their scores before applying the selection formula need not produce the same prediction as calculating expected selection quality separately for each prompt and then averaging the results.

The finite-pool calculation directly reflects the experiment's sampling procedure and shows that prompt-level heterogeneity can reconcile the principal qualitative pattern with the theoretical analysis. It also suggests a practical qualification to the use of $Nq$: for heterogeneous prompt populations, prompt-specific or distributional summaries of selectivity can be more informative than a single aggregate estimate.


The bootstrap intervals above reflect variation across the 20 evaluated prompts, conditional on their cached candidate pools, judgments, and quality measurements. They should therefore not be interpreted as uncertainty over newly generated candidates or the broader population of unseen prompts. The prompt-specific calculations reported here are deterministic conditional on the available cached data.

\end{document}